\pdfoutput=1

\documentclass{article}

\usepackage{microtype}
\usepackage{graphicx}
\usepackage{subcaption}
\usepackage{booktabs}
\usepackage{array}
\usepackage{tabularx}
\usepackage{multirow}
\usepackage{makecell}
\usepackage{pifont}
\usepackage{enumitem}
\usepackage{etoolbox}
\usepackage[table]{xcolor}
\usepackage{xurl}
\usepackage{hyperref}

\usepackage[preprint]{icml2027}

\usepackage{amsmath}
\usepackage{amssymb}
\usepackage{mathtools}
\usepackage{amsthm}

\theoremstyle{plain}
\newtheorem{theorem}{Theorem}[section]
\newtheorem{proposition}{Proposition}[section]

\theoremstyle{definition}
\newtheorem{definition}{Definition}[section]

\theoremstyle{remark}
\newtheorem{remark}[theorem]{Remark}

\definecolor{loopinbg}{RGB}{242, 242, 242}
\definecolor{chkfull}{RGB}{0, 174, 102}
\definecolor{chkpart}{RGB}{245, 176, 39}
\definecolor{chkno}{RGB}{232, 150, 122}
\definecolor{upcol}{RGB}{0, 174, 102}
\definecolor{dncol}{RGB}{240, 86, 78}
\definecolor{eqcol}{RGB}{150, 150, 150}
\definecolor{subhdr}{RGB}{77, 77, 77}
\definecolor{algcomment}{RGB}{0, 20, 115}

\newcommand{\cmark}{\textcolor{chkfull}{\ding{51}}}
\newcommand{\xmark}{\textcolor{chkno}{\ding{55}}}
\newcommand{\pmark}{\textcolor{chkpart}{\ding{51}\kern-0.52em\raisebox{0.18ex}{\rotatebox[origin=c]{30}{\rule{0.75pt}{0.52em}}}}}
\newcommand{\up}[1]{$_{\textcolor{upcol}{\uparrow #1}}$}
\newcommand{\dn}[1]{$_{\textcolor{dncol}{\downarrow #1}}$}
\newcommand{\eq}[1]{$_{\textcolor{eqcol}{#1}}$}
\newcommand{\hl}{\cellcolor{loopinbg}}
\newcommand{\grp}[1]{\multicolumn{12}{@{}l}{\rule{0pt}{8.2pt}\textit{\textcolor{subhdr}{\footnotesize #1}}}}
\newcommand{\grpseven}[1]{\multicolumn{7}{l}{\rule{0pt}{8.0pt}\textit{\textcolor{subhdr}{\footnotesize #1}}}}

\renewcommand{\algorithmicrequire}{\textbf{Input:}}
\renewcommand{\algorithmicensure}{\textbf{Output:}}
\renewcommand{\algorithmiccomment}[1]{\hfill\textcolor{algcomment}{$\triangleright$~\textit{#1}}}
\newcommand{\algstage}[1]{\item[]\textcolor{algcomment}{\textit{// #1}}}
\makeatletter
\patchcmd{\ALC@item}{\hbox to\labelwidth {\unhbox\@tempboxa}}{\hbox to\labelwidth {\hss\unhbox\@tempboxa}}{}{}
\makeatother

\icmltitlerunning{LoopIn: Closed-Loop Latent Reasoning with Frozen Large Language Models}

\begin{document}

\twocolumn[
  \icmltitle{LoopIn: Closed-Loop Latent Reasoning with Frozen Large Language Models}

  \icmlsetsymbol{equal}{*}

  \begin{icmlauthorlist}
    \icmlauthor{Qing-Yuan Shi}{nku_ai}
    \icmlauthor{Zhi-Hui Zhan}{nku_ai}
    \icmlauthor{Jun Zhang}{hanyang}
  \end{icmlauthorlist}

  \icmlaffiliation{nku_ai}{College of Artificial Intelligence, Nankai University, China}
  \icmlaffiliation{hanyang}{Electronic Engineering, Hanyang University, South Korea}
  \icmlcorrespondingauthor{Zhi-Hui Zhan}{apollozhan@163.com}

  \icmlkeywords{Latent Reasoning, Large Language Models, Closed-Loop Feedback, Frozen LLM, Efficient Reasoning, Reinforcement Learning}

  \vskip 0.3in
]

\printAffiliationsAndNotice{}

\begin{abstract}
Latent reasoning lowers chain-of-thought (CoT) token cost in large language models (LLMs) by moving intermediate steps into continuous vectors. Despite recent progress, existing methods face a dilemma: \emph{in-model} methods modify LLM weights, whereas \emph{open-loop modular} methods keep the LLM frozen by leaving it silent until decoding. To address this dilemma, we shift modular latent reasoning from one-way drafting to closed-loop interaction and introduce \textbf{LoopIn}, which pairs a frozen LLM with a lightweight external reasoner. Specifically, the frozen LLM encodes the prompt once and reads each latent draft against the cached prompt, returning hidden-state feedback for the reasoner's bounded multi-round updates. Only the reasoner is trained via supervised fine-tuning and GRPO through the frozen LLM without intermediate supervision, leaving native CoT intact. Across five benchmarks and three frozen backbones (1.5B--8B), LoopIn is: (1)~\textbf{accurate}, outperforming efficient-reasoning and open-loop baselines with up to +3.5 Pass@1 and +7.7 Pass@4 (+11.2 out-of-domain) over native CoT; (2)~\textbf{efficient}, cutting latency and tokens by over 27\% versus Latent Reasoning Tuning with constant KV-cache memory; and (3)~\textbf{feedback-driven}, losing up to 7.6 Pass@1 points without live feedback.
\end{abstract}

\begin{figure}[t]
  \centering
  \includegraphics[width=\columnwidth]{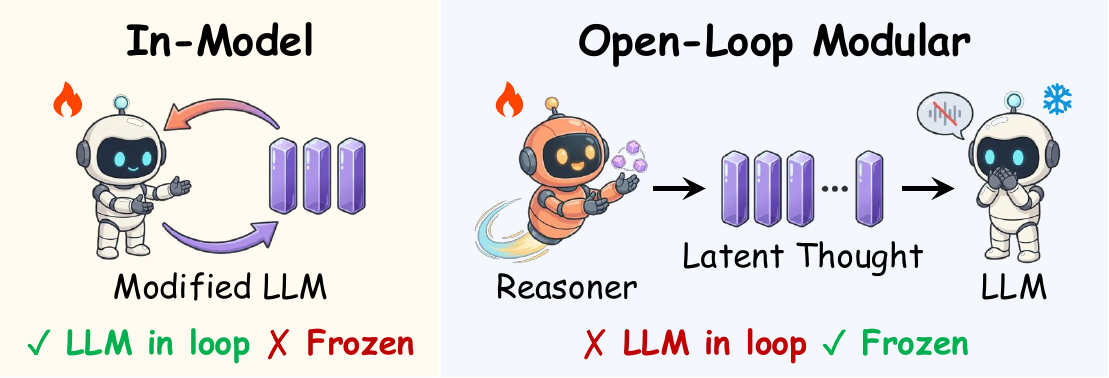}
  \caption{Two existing latent reasoning paradigms: \emph{in-model} methods modify LLM weights, while \emph{open-loop modular} methods leave the frozen LLM silent.}
  \label{fig:paradigms}
  \vskip -0.1in
\end{figure}

\section{Introduction}
\label{sec:intro}

Chain-of-thought (CoT) prompting lets large language models (LLMs) solve multi-step problems by verbalizing intermediate steps~\citep{wei2022chain}. Large reasoning models (LRMs) such as DeepSeek-R1~\citep{guo2025deepseek} and Qwen3~\citep{yang2025qwen3} scale this ability with reinforcement learning. However, their reasoning traces often run far longer than the final answers require~\citep{chen2025overthinking,sui2025overthinking}. Efficient reasoning methods shorten these text traces~\citep{xia2025tokenskip,yi2026shorterbetter,cheng2025optimizing} or skip explicit reasoning altogether~\citep{ma2025reasoning}. Yet shortening still generates text token by token, while skipping often hurts accuracy. This trade-off has motivated \emph{latent reasoning}, which shifts intermediate computation from discrete text tokens into continuous vectors.

Existing latent reasoning methods fall into two families (Figure~\ref{fig:paradigms}). \emph{In-model} methods train the LLM itself to compute in latent space. Early works insert learnable pause tokens~\citep{goyal2024think} or internalize CoT steps gradually~\citep{deng2024explicit}. Later methods feed continuous hidden states back as inputs (Coconut; \citealp{hao2024training}), compress traces into dense vectors (CCoT; \citealp{cheng2024compressed}), or distill explicit CoT into latent chains (CODI; \citealp{shen2025codi}). Looped language models go further by pretraining shared recurrent layers directly into the backbone~\citep{bae2025mixture,geiping2026scaling,zhu2025scaling,wang2026hrm}. In contrast, \emph{open-loop modular} methods keep the LLM frozen and attach a lightweight external network. For instance, SoftCoT~\citep{xu2025softcot} projects soft tokens from an assistant, Latent Reasoning Tuning (LRT; \citealp{jiang2026rethinking}) maps the prompt in one pass, and Latent Recurrent Thoughts~\citep{chen2026latent} iterates inside the external module before decoding.

Despite their progress, these two families face opposite limits on the LLM's role during latent formation. \textbf{First, reasoning inside the LLM requires modifying its weights (Dilemma~1).} An LLM's output hidden states do not lie in the input embedding space its layers were trained to read. Feeding them back therefore requires fine-tuning the backbone~\citep{hao2024training,shen2025codi} or pretraining recurrence into it~\citep{zhu2025scaling}. Every new backbone must then be retrained, and weight updates may degrade its native CoT ability. \textbf{Second, open-loop modularity leaves the frozen LLM silent (Dilemma~2).} To keep the backbone untouched, open-loop modular methods run latent reasoning entirely inside a small external network. The frozen LLM encodes the question at most once and never reads any latent draft before decoding. Thus, the largest model in the system sits unused while the latent thought is formed. A small external module may capture routine calculation patterns on in-domain math, but it lacks the frozen LLM's broad knowledge and reasoning capacity on harder or out-of-domain tasks such as graduate-level science and formal logic. Both dilemmas rest on one assumption: an LLM can join latent reasoning only if its weights are updated. We therefore ask: \emph{can a frozen LLM take part in forming the latent thoughts that it will eventually decode?}

\begin{figure*}[t]
  \centering
  \includegraphics[width=\textwidth, trim=33bp 111bp 23bp 73bp, clip]{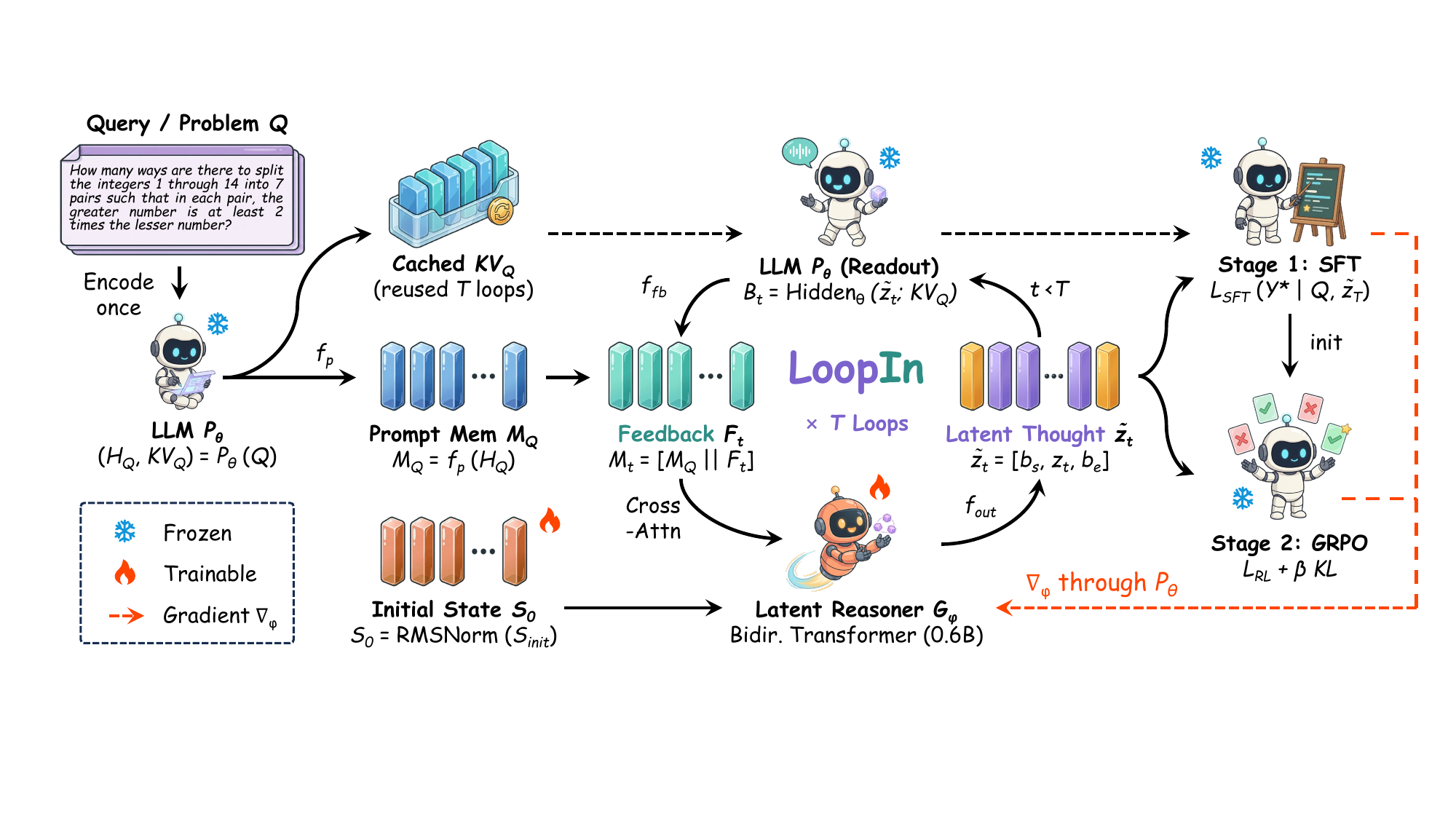}
  \vskip -0.06in
  \caption{Overview of LoopIn. The frozen LLM encodes the question once, caching $\mathrm{KV}_Q$ and producing the prompt memory $M_Q$. In each of $T$ rounds, the reasoner renders its state $S_t$ into a latent thought $\tilde z_t$; the frozen LLM reads $\tilde z_t$ against $\mathrm{KV}_Q$ and returns feedback $F_t$; and $G_\phi$ updates the state using $[M_Q \Vert F_t]$. The final thought $\tilde z_T$ conditions answer decoding. Only $\phi$ is trained, first with SFT and then with GRPO, with gradients passing through the frozen LLM.}
  \label{fig:framework}
  \vskip -0.10in
\end{figure*}

Our answer is yes, because \emph{\textbf{frozen does not mean silent.}} Even without weight updates, a frozen LLM produces informative hidden states whenever it reads a latent draft, and remains differentiable with respect to its inputs. To address both dilemmas, we propose \textbf{LoopIn}, a closed-loop framework that brings a frozen LLM into multi-round latent reasoning without modifying its weights (Figure~\ref{fig:framework}). In each of $T$ rounds, \ding{182}~a lightweight reasoner renders its state into an input-scale latent draft; \ding{183}~the frozen LLM reads the draft against its cached prompt KV and returns hidden-state feedback; and \ding{184}~the reasoner refines its state using both the prompt memory and this feedback with a bounded residual update. By mapping the LLM's hidden states back to its input space, LoopIn avoids modifying the backbone (Dilemma~1), while reading every draft gives the frozen LLM a say in each round (Dilemma~2). Only the reasoner ($\approx 0.48\mathrm{B}$ parameters) is trained, first with supervised fine-tuning (SFT) and then with GRPO~\citep{shao2024deepseekmath} through the frozen LLM, without supervising intermediate drafts. Since the LLM's weights and decoding rule remain unchanged, LoopIn can be attached on demand or detached to restore native CoT.

Our contributions are summarized as follows:
\begin{itemize}[label=\ding{182},align=left,leftmargin=*,labelsep=4pt,itemsep=2pt plus 0.5pt,topsep=3pt plus 1pt,parsep=0pt]
  \item[\ding{182}] \textbf{\emph{Paradigm Reformulation.}} We identify the LLM's role during latent formation as a key gap between in-model and open-loop modular methods, reformulating modular latent reasoning from one-way open-loop drafting into closed-loop interaction with a frozen LLM.
  \item[\ding{183}] \textbf{\emph{Practical Solution.}} We propose LoopIn, which pairs a lightweight bidirectional reasoner with a frozen LLM over $T$ rounds via hidden-state feedback, provably bounded state updates, and two-stage SFT and GRPO training through the frozen backbone, while leaving native CoT intact when detached.
  \item[\ding{184}] \textbf{\emph{Experimental Validation.}} Evaluations across five math, logic, and science benchmarks and three frozen backbones (1.5B--8B) show that LoopIn is: (1)~\textbf{accurate and scalable}, reaching 59.7\% Pass@1 and 73.6\% Pass@4 on Qwen3-4B and +7.7 Pass@4 (+11.2 out-of-domain) on DeepSeek-R1-Distill-Llama-8B; (2)~\textbf{efficient}, cutting latency and output tokens by over 27\% versus LRT without growing the prompt KV cache; and (3)~\textbf{feedback-driven}, as removing live LLM feedback drops Pass@1 by 3.7 points on 4B and 7.6 on 8B (GPQA by 8.6 and 12.2).
\end{itemize}

\section{Related Work}
\label{sec:related}
\paragraph{Efficient CoT Reasoning.}
Prior work cuts CoT cost in two ways. (1)~\emph{Trace compression or skipping} fine-tunes LLMs on shorter rationales, such as C3oT~\citep{kang2025c3ot} and TokenSkip~\citep{xia2025tokenskip}, or skips traces as in NoThinking~\citep{ma2025reasoning}. (2)~\emph{Length-aware RL} rewards shorter rollouts, including O1-Pruner~\citep{luo2025o1}, ThinkPrune~\citep{hou2025thinkprune}, ShorterBetter~\citep{yi2026shorterbetter}, and LC-R1~\citep{cheng2025optimizing}. However, these methods still decode text token by token (or skip reasoning) and usually update LLM weights, whereas LoopIn refines continuous thoughts with a frozen LLM.

\paragraph{In-Model and Looped Reasoning.}
Many studies reason in continuous states inside the LLM along two routes. (1)~\emph{Latent CoT internalization} trains an LLM to replace text steps with hidden states, using pause tokens~\citep{goyal2024think}, stepwise internalization~\citep{deng2024explicit}, fed-back continuous thoughts (Coconut; \citealp{hao2024training}), compressed tokens (CCoT; \citealp{cheng2024compressed}), or self-distillation (CODI; \citealp{shen2025codi}). Later works add parallel Jacobi updates (PCCoT; \citealp{wu2025parallel}), RL-based dynamic compression (CoLaR; \citealp{tan2025think}), step-level supervision (SIM-CoT; \citealp{wei2026simcot}), and vocabulary-space superpositions (Latent-SFT; \citealp{deng2026latent}). (2)~\emph{Looped language models} build recurrence into Transformers via shared layers~\citep{dehghani2018universal,saunshi2025reasoning}. Recent works scale recurrent-depth backbones~\citep{bae2025mixture,geiping2026scaling,zhu2025scaling,wang2026hrm,yang2026loopcoder,zeng2026scaling}, alongside recurrent stability~\citep{yang2026stabilizing}, inference efficiency~\citep{chen2026hybrid,song2026loopfold,vendrell2026memory,zhang2026sinkloop}, and recurrent composition~\citep{chandradevan2026depth,zhu2026loops}. However, both routes modify or pretrain backbone weights, whereas LoopIn keeps the LLM frozen and caches prompt KV once.

\paragraph{Modular Latent Reasoning.}
Closer to our setting, modular methods freeze the LLM and attach lightweight modules. Open-loop designs never let the frozen LLM read intermediate drafts: SoftCoT~\citep{xu2025softcot} projects soft tokens from an assistant model, LRT~\citep{jiang2026rethinking} maps the prompt to a latent block in one pass, and Latent Recurrent Thoughts~\citep{chen2026latent} iterates inside the external module alone. A few recent works query the frozen LLM across steps. Self-SoftCoT~\citep{dong2026self} generates a few soft tokens sequentially with position-specific projections. SelfMorph~\citep{wu2026compute} routes internal computation topologies without an external latent state, while concurrent INTACT~\citep{tire2026intact} appends latent prefix blocks iteratively with step-level distillation. LoopIn instead refines a fixed-length bidirectional state in place via cross-attention to prompt memory and LLM feedback, with bounded updates and end-to-end training without latent-level supervision.

\section{LoopIn}
\label{sec:method}

Figure~\ref{fig:framework} shows the overall workflow of LoopIn, which pairs a frozen decoder-only LLM $P_\theta$ with a lightweight latent reasoner $G_\phi$ in a closed loop before decoding. We first formalize the problem (\S\ref{sec:formulation}), then describe one round of the loop (\S\ref{sec:loop}), and finally detail training (\S\ref{sec:training}).

\subsection{Problem Formulation}
\label{sec:formulation}

Let $Q$ be a question of length $|Q|$, and let $P_\theta$ be a frozen decoder-only LLM with embedding dimension $d$. A modular latent reasoner with parameters $\phi$ outputs $L$ continuous vectors $z \in \mathbb{R}^{L \times d}$. These vectors replace a text reasoning trace after $Q$, and the LLM decodes as
\begin{equation}
  Y \sim P_\theta(\cdot \mid Q, z).
  \label{eq:decode}
\end{equation}
Only $\phi$ is trained, while $\theta$ stays fixed.

Existing modular methods build $z$ in an open loop: the reasoner maps the question to $z$ in a single pass, and the LLM does not read $z$ until decoding. LoopIn instead builds $z$ in a closed loop, where the frozen LLM reads each draft and returns hidden-state feedback.

\begin{definition}[Closed-Loop Latent Reasoning]
\label{def:closed_loop}
Given a frozen LLM $P_\theta$ and loop depth $T \ge 1$, a closed-loop latent reasoner $(S_0, \mathcal{P}_\phi, R_\theta, \Psi_\phi)$ maintains a state $S_t \in \mathbb{R}^{L \times d_r}$ and updates it for $t = 0, \dots, T-1$ by
\begin{equation}
\begin{gathered}
  \tilde z_t = \mathcal{P}_\phi(S_t), \qquad B_t = R_\theta(\tilde z_t; Q), \\
  S_{t+1} = \Psi_\phi(S_t, B_t; Q, t),
\end{gathered}
  \label{eq:closed_loop}
\end{equation}
where $\mathcal{P}_\phi$ maps the state to the LLM input space, $R_\theta$ reads the draft $\tilde z_t$ conditioned on $Q$ and returns hidden states $B_t$, and $\Psi_\phi$ updates the state using $Q$ and $B_t$. After $T$ rounds, the LLM decodes from $\tilde z_T = \mathcal{P}_\phi(S_T)$.
\end{definition}

Open-loop modular methods are the special case with $B_t = \varnothing$. In LoopIn, the frozen LLM plays two roles: it acts as a reader in every round and as the decoder at the end.

\paragraph{Objective.}
Given a task distribution $\mathcal{D}$ over $(Q, Y^\star)$ and score $U(Y; Q, Y^\star)$, LoopIn freezes $\theta$ and trains only $\phi$:
\begin{equation}
\begin{gathered}
  \max_{\phi}\ \mathbb{E}_{(Q, Y^\star)\sim \mathcal{D},\, Y \sim \pi_\phi(\cdot \mid Q)}\big[U(Y; Q, Y^\star)\big], \\
  \pi_\phi(Y \mid Q) = P_\theta\big(Y \mid Q, \tilde z_T(\phi)\big).
\end{gathered}
\label{eq:objective}
\end{equation}

\subsection{One Round of LoopIn}
\label{sec:loop}

\paragraph{Prompt encoding.}
LoopIn first runs the frozen LLM on $Q$ once without gradients, obtaining its final-layer hidden states $H_Q \in \mathbb{R}^{|Q|\times d}$ and key--value cache $\mathrm{KV}_Q$:
\begin{equation}
  (H_Q, \mathrm{KV}_Q) = P_\theta(Q), \qquad M_Q = f_{\mathrm{p}}(H_Q),
  \label{eq:prompt_enc}
\end{equation}
where $f_{\mathrm{p}}$ is a bias-free linear layer mapping $H_Q$ to the prompt memory $M_Q \in \mathbb{R}^{|Q|\times d_r}$. Both $M_Q$ and $\mathrm{KV}_Q$ are computed once and reused in every round and at decoding.

\paragraph{Latent state.}
The reasoner keeps $L$ latent slots $S_t \in \mathbb{R}^{L \times d_r}$, initialized per slot as $S_0 = \mathrm{RMSNorm}(S_{\mathrm{init}})$ (learnable $S_{\mathrm{init}}$). At round $t$, $\mathcal{P}_\phi$ renders:
\begin{equation}
  z_t = \gamma_z\,\mathrm{RMSNorm}\big(f_{\mathrm{out}}(S_t)\big), \quad \tilde z_t = [\,b_s,\, z_t,\, b_e\,],
  \label{eq:render}
\end{equation}
where $f_{\mathrm{out}}$ is a bias-free linear layer producing $z_t \in \mathbb{R}^{L \times d}$, and $b_s, b_e \in \mathbb{R}^d$ are learnable start and end embeddings. Scaling by $\gamma_z$ ($\gamma_z = 0.03$) keeps each latent vector at the scale of ordinary token embeddings in every round.

\paragraph{LLM feedback.}
The frozen LLM reads $\tilde z_t$ after the cached prompt without modifying $\mathrm{KV}_Q$:
\begin{equation}
  B_t = \mathrm{Hidden}_\theta(\tilde z_t;\, \mathrm{KV}_Q), \qquad F_t = f_{\mathrm{fb}}(B_t),
  \label{eq:read}
\end{equation}
where $\mathrm{Hidden}_\theta$ runs one parallel forward pass over the $L+2$ new positions and collects the final-layer hidden states $B_t \in \mathbb{R}^{L \times d}$ at the $L$ latent positions. A bias-free linear layer $f_{\mathrm{fb}}$ projects $B_t$ to $F_t \in \mathbb{R}^{L \times d_r}$. As $\tilde z_t$ changes across rounds, $F_t$ reflects the LLM's reading of the current draft. Moreover, since this pass does not extend $\mathrm{KV}_Q$, KV-cache memory does not grow with $T$.

\paragraph{State refinement.}
The reasoner concatenates the prompt memory and feedback into $M_t = [M_Q \,\Vert\, F_t] \in \mathbb{R}^{(|Q|+L)\times d_r}$ and computes a candidate state:
\begin{equation}
  \hat S_{t+1} = G_\phi(S_t + e_t;\, M_t),
  \label{eq:refine}
\end{equation}
where $e_t \in \mathbb{R}^{d_r}$ is a learned round embedding added to each slot. We initialize $G_\phi$ from the 28 Transformer layers of Qwen3-Embedding-0.6B~\citep{zhang2025qwen3} ($d_r = 1024$, dropping the unused token embeddings and output head). We replace its causal mask with a bidirectional mask so all $L$ slots attend to each other. To read $M_t$, we insert a gated cross-attention adapter before every fourth layer ($\ell \in \mathcal{I}_{\mathrm{ca}} = \{0,4,8,12,16,20,24\}$):
\begin{equation}
  U \leftarrow U + g_\ell\,\mathrm{CrossAttn}_\ell(U,\, M_t), \qquad g_\ell = \sigma(a_\ell),
  \label{eq:adapter}
\end{equation}
where $U \in \mathbb{R}^{L \times d_r}$ is the slot state entering layer $\ell$, and $\mathrm{CrossAttn}_\ell$ applies separate $\mathrm{RMSNorm}$ layers to $U$ and $M_t$ before projection. Each gate $g_\ell$ starts at $0.1$ ($a_\ell = \mathrm{logit}(0.1)$) for gentle early updates (Appendix~\ref{app:arch}).

\paragraph{Bounded update.}
Instead of overwriting $S_t$ with $\hat S_{t+1}$, we clip each slot's step and re-normalize:
\begin{equation}
\begin{gathered}
  u_t^{(i)} = \mathrm{Clip}_{\gamma_s}\big(\hat S_{t+1}^{(i)} - S_t^{(i)}\big), \\
  S_{t+1}^{(i)} = \mathrm{RMSNorm}\big(S_t^{(i)} + u_t^{(i)}\big),
\end{gathered}
  \label{eq:update}
\end{equation}
for $i = 1, \dots, L$, where $\mathrm{Clip}_{\gamma_s}(v)$ rescales $v$ by $\min\big(1,\, \gamma_s / \max(\|v\|_{\mathrm{RMS}}, \epsilon)\big)$ to cap its RMS norm at $\gamma_s$ ($\gamma_s = 0.5$). Together with Eq.~\eqref{eq:render}, this update enforces explicit scale and step bounds in every round:

\begin{proposition}[Bounded State Dynamics]
\label{prop:bounded_dynamics}
With unit-weight $\mathrm{RMSNorm}$ (omitting $\epsilon$), nonzero inputs, and $\gamma_s \in (0, 1)$, Eqs.~\eqref{eq:render} and~\eqref{eq:update} guarantee for every round $t \ge 0$ and slot $i \in \{1, \dots, L\}$:
\begin{equation}
\begin{gathered}
  \|z_t^{(i)}\|_{\mathrm{RMS}} = \gamma_z, \qquad \cos\big(S_t^{(i)}, S_{t+1}^{(i)}\big) \ge \sqrt{1 - \gamma_s^2}, \\
  \left\|\frac{\partial\,\mathrm{RMSNorm}(y_t^{(i)})}{\partial y_t^{(i)}}\right\|_2 \le \frac{1}{1 - \gamma_s},
\end{gathered}
  \label{eq:prop_bounds}
\end{equation}
where $y_t^{(i)} = S_t^{(i)} + u_t^{(i)}$ (angle change $\le \arcsin\gamma_s$).
\end{proposition}

Thus every draft enters the frozen LLM at the same scale $\gamma_z$, consecutive states cannot jump arbitrarily far, and the normalization Jacobian stays bounded across unrolled rounds. At $\gamma_s = 0.5$, each slot's cosine stays above $\sqrt{3}/2 \approx 0.866$ (at most $30^\circ$ rotation), matching the smooth convergence in \S\ref{sec:depth_dynamics}. Appendix~\ref{app:proofs} gives the proof and the extension to learned positive RMSNorm weights.

\paragraph{Decoding.}
After $T$ rounds, Eq.~\eqref{eq:render} maps $S_T$ to $\tilde z_T$. The frozen LLM then decodes $Y \sim P_\theta(\cdot \mid Q, \tilde z_T)$ using the cached $\mathrm{KV}_Q$. Since LoopIn leaves $\theta$ and the decoding rule unchanged, it can be attached as needed or detached to restore native CoT. Algorithm~\ref{alg:loopin} summarizes inference.

\begin{algorithm}[t]
\caption{LoopIn Inference}
\label{alg:loopin}
\begin{footnotesize}
\raggedright
\begin{algorithmic}[1]
  \REQUIRE Question $Q$, frozen LLM $P_\theta$, reasoner $\phi$, depth $T$.
  \ENSURE Answer $Y$.
  \item[{\makebox[\labelwidth][l]{\textbf{Begin}}}]~
  \algstage{Encode question once and initialize}
  \STATE $(H_Q,\mathrm{KV}_Q) \leftarrow P_\theta(Q)$; \quad $M_Q \leftarrow f_{\mathrm{p}}(H_Q)$
  \STATE $S_0 \leftarrow \mathrm{RMSNorm}(S_{\mathrm{init}})$
  \algstage{Closed-loop refinement}
  \FOR{$t = 0, \dots, T-1$}
    \STATE $z_t \leftarrow \gamma_z\,\mathrm{RMSNorm}(f_{\mathrm{out}}(S_t))$
    \STATE $\tilde z_t \leftarrow [\,b_s,\, z_t,\, b_e\,]$
    \STATE $B_t \leftarrow \mathrm{Hidden}_\theta(\tilde z_t;\,\mathrm{KV}_Q)$ \COMMENT{LLM feedback}
    \STATE $F_t \leftarrow f_{\mathrm{fb}}(B_t)$; \quad $M_t \leftarrow [M_Q \Vert F_t]$
    \STATE $\hat S_{t+1} \leftarrow G_\phi(S_t + e_t;\, M_t)$
    \STATE $S_{t+1} \leftarrow \mathrm{RMSNorm}\big(S_t + \mathrm{Clip}_{\gamma_s}(\hat S_{t+1} - S_t)\big)$
  \ENDFOR
  \algstage{Decode final answer}
  \STATE Map $S_T$ to $\tilde z_T$ via Eq.~\eqref{eq:render}
  \STATE \textbf{return} $Y \sim P_\theta(\cdot \mid Q, \tilde z_T)$ \COMMENT{reuse $\mathrm{KV}_Q$}
  \item[{\makebox[\labelwidth][l]{\textbf{End}}}]~
\end{algorithmic}
\end{footnotesize}
\end{algorithm}

\subsection{Training}
\label{sec:training}

The trainable parameters $\phi$ ($\approx 0.48\mathrm{B}$ in total) include $G_\phi$, its cross-attention adapters, the linear maps $f_{\mathrm{p}}, f_{\mathrm{fb}}, f_{\mathrm{out}}$, the initial state $S_{\mathrm{init}}$, the round embeddings $\{e_t\}$, and the boundaries $b_s, b_e$. Even though $\theta$ is frozen, $P_\theta$ is differentiable with respect to its input embeddings. Writing one round of Eq.~\eqref{eq:closed_loop} as $S_{t+1} = \Psi_\phi(S_t, R_\theta(\mathcal{P}_\phi(S_t); Q); Q, t)$, the per-round state Jacobian splits into two paths:
\begin{equation}
  \mathbf{J}_t = \frac{\mathrm{d} S_{t+1}}{\mathrm{d} S_t}
  = \underbrace{\frac{\partial \Psi_\phi}{\partial S_t}}_{\mathbf{J}_t^{\mathrm{int}}}
  + \underbrace{\frac{\partial \Psi_\phi}{\partial B_t}\frac{\partial R_\theta(\tilde z_t; Q)}{\partial \tilde z_t}\frac{\partial \mathcal{P}_\phi}{\partial S_t}}_{\mathbf{J}_t^{\mathrm{fb}}}.
  \label{eq:jac_decomp}
\end{equation}
In open-loop modular methods, $B_t = \varnothing$ and $\mathbf{J}_t^{\mathrm{fb}} = \mathbf{0}$. In LoopIn, $\mathbf{J}_t^{\mathrm{fb}}$ passes gradients from the answer loss through the frozen LLM's input Jacobian $\partial R_\theta / \partial \tilde z_t$ back into earlier drafts (full unrolled derivation in Appendix~\ref{app:proofs}). Only the one-time prompt encoding $H_Q$ is detached. We train $\phi$ in two stages from decoded outputs alone, with no direct supervision on latent vectors or intermediate drafts.

\paragraph{Stage 1: SFT.}
We first train $\phi$ so the frozen LLM assigns high probability to a reference solution $Y^\star = (y_1, \dots, y_N)$. We unroll $T_{\mathrm{SFT}} = 4$ rounds and minimize the negative log-likelihood on target tokens:
\begin{equation}
  \mathcal{L}_{\mathrm{SFT}}(\phi) = -\frac{1}{N}\!\sum_{j=1}^{N}\log P_\theta\!\big(y_j \mid Q, \tilde z_{T_{\mathrm{SFT}}}(\phi), y_{<j}\big).
  \label{eq:sft}
\end{equation}

\paragraph{Stage 2: GRPO.}
SFT imitates a single reference solution per question, while multiple latent thoughts can lead to a correct answer. We refine the SFT reasoner with GRPO~\citep{shao2024deepseekmath} on the policy $\pi_\phi(Y \mid Q) = P_\theta(Y \mid Q, \tilde z_T(\phi))$. For each question $Q$, we run $T_{\mathrm{RL}} = 3$ rounds (matching inference $T = 3$; \S\ref{sec:depth_dynamics}) and sample $K$ answers $\{Y_k\}_{k=1}^K$ from $P_\theta$. Each answer gets a reward $r_k = U(Y_k; Q, Y^\star) \in \{0, 1\}$, normalized within the group to $A_k = (r_k - \bar r) / \sigma_r$ (skipping zero-variance groups). We minimize
\begin{equation}
\begin{gathered}
  \mathcal{L}_{\mathrm{RL}}(\phi) = -\frac{1}{K}\sum_{k=1}^{K} \ell_k + \beta\,\widehat{\mathbb{D}}_{\mathrm{KL}}\big(\pi_\phi \,\Vert\, \pi_{\mathrm{SFT}}\big), \\
  \ell_k = \frac{1}{|Y_k|}\sum_{j=1}^{|Y_k|} \min\big(\rho_{k,j} A_k,\ \bar\rho_{k,j} A_k\big),
\end{gathered}
\label{eq:grpo}
\end{equation}
where $\rho_{k,j}$ is the token-level probability ratio between $\pi_\phi$ and the sampling policy, $\bar\rho_{k,j} = \mathrm{clip}(\rho_{k,j}, 1-\epsilon_{\mathrm{low}}, 1+\epsilon_{\mathrm{high}})$ uses asymmetric clipping bounds~\citep{yu2026dapo}, and $\widehat{\mathbb{D}}_{\mathrm{KL}}$ is the per-token non-negative KL estimator $e^{\Delta} - \Delta - 1$ ($\Delta = \log\pi_{\mathrm{SFT}} - \log\pi_\phi$) relative to the fixed SFT checkpoint. Since the frozen LLM produces every rollout, any policy gain comes from better latent thoughts.

\section{Experiments}
\label{sec:exp}

\begin{table*}[t]
\centering
\caption{Pass@1 and Pass@4 accuracy (\%) across five benchmarks and three backbones. Frz., Lat., and CL.\ denote frozen LLM, latent reasoning, and multi-round closed-loop feedback (\xmark\ none, \pmark\ single-round, \cmark\ multi-round). \textbf{Bold} and \underline{underlined} mark best and second-best results; subscripts show changes over each block's Base (non-thinking on Qwen3-4B; $^\dagger$from \protect\citet{jiang2026rethinking}).}
\label{tab:main_results}
\vskip 0.04in
\small
\renewcommand{\arraystretch}{1.0}
\setlength{\tabcolsep}{3.35pt}
\setlength{\aboverulesep}{0pt}
\setlength{\belowrulesep}{0pt}
\begin{tabular}{@{}w{l}{8.5em}|ccc|w{c}{4.0em}w{c}{4.5em}w{c}{4.5em}w{c}{4.3em}w{c}{4.0em}w{c}{4.2em}w{c}{4.4em}w{c}{2.6em}@{}}
\Xhline{1.0pt}
\multirow{2}{*}{Method} & \multirow{2}{*}{Frz.} & \multirow{2}{*}{Lat.} & \multirow{2}{*}{CL.}
 & \multicolumn{4}{c}{In-Domain (Math)} & \multicolumn{3}{c}{Out-of-Domain} & \multirow{2}{*}{Avg.} \\
\cmidrule(lr){5-8} \cmidrule(lr){9-11}
 & & & & AMC & MATH-500 & GSM8K & ID Avg. & LSAT & GPQA & OOD Avg. & \\
\Xhline{0.8pt}
\grp{DeepSeek-R1-Distill-Qwen-1.5B \ (Pass@1)} \\
Base$^\dagger$               & \cmark & \xmark & \xmark & 42.9 & 67.5 & \underline{79.1} & 63.2 & 21.0 & 28.2 & 24.6 & 47.7 \\
NoThinking$^\dagger$         & \cmark & \xmark & \xmark & 40.3\dn{2.6} & 66.7\dn{0.8} & 75.0\dn{4.1} & 60.7\dn{2.5} & \underline{22.7}\up{1.7} & 25.9\dn{2.3} & 24.3\dn{0.3} & 46.1 \\
ShorterBetter$^\dagger$      & \xmark & \xmark & \xmark & 36.3\dn{6.6} & 55.8\dn{11.7} & 60.8\dn{18.3} & 51.0\dn{12.2} & 18.3\dn{2.7} & 28.4\up{0.2} & 23.4\dn{1.2} & 39.9 \\
LC-R1$^\dagger$              & \xmark & \xmark & \xmark & \textbf{44.9}\up{2.0} & \underline{68.0}\up{0.5} & 79.0\dn{0.1} & \textbf{64.0}\up{0.8} & 20.2\dn{0.8} & \underline{30.6}\up{2.4} & 25.4\up{0.8} & 48.5 \\
LRT$^\dagger$                & \cmark & \cmark & \xmark & 42.5\dn{0.4} & \textbf{68.5}\up{1.0} & 79.0\dn{0.1} & \underline{63.3}\up{0.1} & 22.4\up{1.4} & \underline{30.6}\up{2.4} & \underline{26.5}\up{1.9} & \underline{48.6} \\
\hl\textbf{LoopIn} & \hl\cmark & \hl\cmark & \hl\cmark & \hl\underline{44.6}\up{1.7} & \hl 67.0\dn{0.5} & \hl\textbf{80.4}\up{1.3} & \hl\textbf{64.0}\up{0.8} & \hl\textbf{24.4}\up{3.4} & \hl\textbf{30.8}\up{2.6} & \hl\textbf{27.6}\up{3.0} & \hl\textbf{49.4} \\
\hline
\grp{Qwen3-4B \ (Pass@1)} \\
Base                         & \cmark & \xmark & \xmark & \underline{47.6} & 72.2 & 89.6 & 69.8 & 37.4 & 37.9 & 37.7 & 56.9 \\
LRT                          & \cmark & \cmark & \xmark & 45.8\dn{1.8} & \underline{73.4}\up{1.2} & \underline{91.6}\up{2.0} & 70.3\up{0.5} & 38.7\up{1.3} & \underline{38.9}\up{1.0} & 38.8\up{1.1} & 57.7 \\
LoopIn-1U                    & \cmark & \cmark & \pmark & 47.0\dn{0.6} & \underline{73.4}\up{1.2} & 91.5\up{1.9} & \underline{70.6}\up{0.8} & \underline{39.6}\up{2.2} & \underline{38.9}\up{1.0} & \underline{39.3}\up{1.6} & \underline{58.1} \\
\hl\textbf{LoopIn} & \hl\cmark & \hl\cmark & \hl\cmark & \hl\textbf{48.2}\up{0.6} & \hl\textbf{75.0}\up{2.8} & \hl\textbf{92.3}\up{2.7} & \hl\textbf{71.8}\up{2.0} & \hl\textbf{41.3}\up{3.9} & \hl\textbf{41.4}\up{3.5} & \hl\textbf{41.4}\up{3.7} & \hl\textbf{59.7} \\
\hline
\grp{Qwen3-4B \ (Pass@4)} \\
Base                         & \cmark & \xmark & \xmark & \underline{59.0} & \underline{82.2} & 93.9 & \underline{78.4} & 62.2 & 52.5 & 57.4 & 70.0 \\
LRT                          & \cmark & \cmark & \xmark & 55.4\dn{3.6} & 81.2\dn{1.0} & 95.6\up{1.7} & 77.4\dn{1.0} & 58.7\dn{3.5} & \underline{59.6}\up{7.1} & 59.2\up{1.8} & 70.1 \\
LoopIn-1U                    & \cmark & \cmark & \pmark & 56.6\dn{2.4} & 80.4\dn{1.8} & \underline{95.8}\up{1.9} & 77.6\dn{0.8} & \underline{63.5}\up{1.3} & \underline{59.6}\up{7.1} & \underline{61.6}\up{4.2} & \underline{71.2} \\
\hl\textbf{LoopIn} & \hl\cmark & \hl\cmark & \hl\cmark & \hl\textbf{61.5}\up{2.5} & \hl\textbf{83.0}\up{0.8} & \hl\textbf{96.1}\up{2.2} & \hl\textbf{80.2}\up{1.8} & \hl\textbf{64.8}\up{2.6} & \hl\textbf{62.6}\up{10.1} & \hl\textbf{63.7}\up{6.3} & \hl\textbf{73.6} \\
\hline
\grp{DeepSeek-R1-Distill-Llama-8B \ (Pass@1)} \\
Base                         & \cmark & \xmark & \xmark & 36.1 & 61.4 & 80.6 & 59.4 & 22.6 & \textbf{36.4} & 29.5 & 47.4 \\
\hl\textbf{LoopIn} & \hl\cmark & \hl\cmark & \hl\cmark & \hl\textbf{43.4}\up{7.3} & \hl\textbf{64.6}\up{3.2} & \hl\textbf{81.7}\up{1.1} & \hl\textbf{63.2}\up{3.8} & \hl\textbf{28.3}\up{5.7} & \hl\textbf{36.4}\eq{0.0} & \hl\textbf{32.4}\up{2.9} & \hl\textbf{50.9} \\
\hline
\grp{DeepSeek-R1-Distill-Llama-8B \ (Pass@4)} \\
Base                         & \cmark & \xmark & \xmark & 51.8 & 72.6 & 93.9 & 72.8 & 36.1 & 51.0 & 43.6 & 61.1 \\
\hl\textbf{LoopIn} & \hl\cmark & \hl\cmark & \hl\cmark & \hl\textbf{61.5}\up{9.7} & \hl\textbf{79.0}\up{6.4} & \hl\textbf{94.0}\up{0.1} & \hl\textbf{78.2}\up{5.4} & \hl\textbf{44.8}\up{8.7} & \hl\textbf{64.7}\up{13.7} & \hl\textbf{54.8}\up{11.2} & \hl\textbf{68.8} \\
\Xhline{1.0pt}
\end{tabular}
\vskip -0.10in
\end{table*}

\subsection{Experimental Setup}
\label{sec:setup}

\paragraph{Benchmarks and Metrics.}
We evaluate LoopIn on five public benchmarks across two groups. (1)~\emph{In-domain math reasoning} includes AMC, MATH-500~\citep{hendrycks2021measuring,lightman2024let}, and GSM8K~\citep{cobbe2021training}. (2)~\emph{Out-of-domain reasoning} includes LSAT (LSAT-AR from AGIEval; \citealp{zhong2024agieval}) for logical reasoning and GPQA (GPQA Diamond; \citealp{rein2024gpqa}) for graduate-level science. All training data is mathematical, so LSAT and GPQA test transfer outside math. We measure Pass@1 and Pass@4, reporting in-domain (ID~Avg.), out-of-domain (OOD~Avg.), and overall five-benchmark averages; benchmark sizes appear in Appendix~\ref{app:setup}.

\paragraph{Baselines.}
We compare LoopIn with three groups of baselines. (1)~\emph{Native decoding} (Base) runs each frozen LLM directly; on Qwen3-4B, Base uses non-thinking mode. (2)~\emph{Token-level efficient reasoning} includes NoThinking~\citep{ma2025reasoning}, which skips explicit traces, and ShorterBetter~\citep{yi2026shorterbetter} and LC-R1~\citep{cheng2025optimizing}, which update LLM weights via length-aware RL. (3)~\emph{Modular latent reasoning} keeps the LLM frozen. We include open-loop LRT~\citep{jiang2026rethinking} and single-round LoopIn-1U ($T = 1$) to isolate multi-round refinement.

\paragraph{Implementation Details.}
We test LoopIn on three frozen LLMs: DeepSeek-R1-Distill-Qwen-1.5B~\citep{guo2025deepseek}, Qwen3-4B~\citep{yang2025qwen3}, and DeepSeek-R1-Distill-Llama-8B~\citep{guo2025deepseek}. The 1.5B model compares with published Pass@1 baselines from \citet{jiang2026rethinking}. Qwen3-4B compares native decoding and modular latent baselines trained with the same recipe. Llama-8B tests transfer to a larger model family. Across all three backbones, the reasoner uses $L = 256$ latent slots ($\approx 0.48\mathrm{B}$ trainable parameters). Stage-1 SFT trains on OpenR1-Math-220k~\citep{face2025open} for two epochs with $T_{\mathrm{SFT}} = 4$. Stage-2 GRPO trains on the GSM8K training split for 50 steps (plus 25 steps on MATH for 1.5B) with $T_{\mathrm{RL}} = 3$. We fix inference depth at $T = 3$ from an SFT depth sweep (Appendix~\ref{app:depth}). In our evaluation, all methods decode with temperature $0.6$, top-$p$ $0.95$, and a 1,024-token cap using s1 budget forcing~\citep{muennighoff2025s1}. Full hyperparameters and compute details are given in Appendix~\ref{app:setup}.

\subsection{Main Results}
\label{sec:main_results}

Table~\ref{tab:main_results} compares LoopIn with native decoding, token-level efficient reasoning, and modular latent baselines across five benchmarks and three frozen backbones.

\paragraph{Efficient Baselines.}
On DeepSeek-R1-Distill-Qwen-1.5B, LoopIn reaches the highest overall Pass@1 at 49.4\% (+1.7 over Base) without updating LLM weights. Skipping or shortening text traces hurts performance: NoThinking and ShorterBetter drop to 46.1\% and 39.9\%. Weight-updating LC-R1 ties LoopIn on in-domain math (64.0\% ID~Avg.), but its out-of-domain gain (+0.8 OOD~Avg.) trails both open-loop LRT (+1.9) and LoopIn (+3.0). Overall, LoopIn outperforms both LC-R1 (+0.9) and LRT (+0.8) and ranks first on both non-math tasks.

\paragraph{Closed-Loop Gains.}
On Qwen3-4B, all latent methods share the same training recipe and 1,024-token budget, isolating the role of closed-loop feedback. At Pass@1, accuracy rises steadily with feedback: from Base (56.9\%) to open-loop LRT (+0.8), single-round LoopIn-1U (+1.2), and three-round LoopIn (+2.8, reaching 59.7\% and leading on all five benchmarks). The margin is widest outside math, where LoopIn gains 3.7 points in OOD~Avg.\ versus 1.1 for LRT. All latent modules train only on math. Open-loop modules therefore fit mainly in-domain patterns, while closed-loop reads let the frozen LLM bring its broader science and logic knowledge into each round. Across five runs (Appendix~\ref{app:variability}), LoopIn stays above LRT on every task.

\paragraph{Multi-Sample Decoding.}
Multi-sample decoding on Qwen3-4B exposes a clear limit of open-loop conditioning. At Pass@4, open-loop LRT stays nearly flat over Base (70.1\% vs.\ 70.0\%) and falls below Base on in-domain math ($-1.0$ ID~Avg.) and LSAT ($-3.5$). Single-round LoopIn-1U recovers part of this loss (71.2\%) but still trails Base on math ($-0.8$ ID~Avg.). Conditioning on a one-shot external block appears to narrow the range of solutions the LLM explores across samples. By contrast, three-round LoopIn improves over Base on all five benchmarks, reaching 73.6\% (+3.6 overall, +6.3 OOD~Avg., and +10.1 on GPQA).

\paragraph{Backbone Transfer.}
LoopIn also transfers to frozen DeepSeek-R1-Distill-Llama-8B without increasing the 0.48B reasoner's size. Across the three backbones, LoopIn's Pass@1 gain over Base grows from 1.5B (+1.7) and 4B (+2.8) to 8B (+3.5, from 47.4\% to 50.9\%). At Pass@4, the gain more than doubles from 4B (+3.6) to 8B (+7.7, reaching 68.8\%), led by an 11.2-point jump in OOD~Avg.\ (+13.7 on GPQA). In an open-loop design, a small fixed module becomes a bottleneck as the LLM grows. In LoopIn, the same reasoner reads a stronger frozen LLM each round, so gains grow with the backbone.

\subsection{Efficiency}
\label{sec:efficiency}

\begin{figure*}[t]
  \centering
  \includegraphics[width=\textwidth]{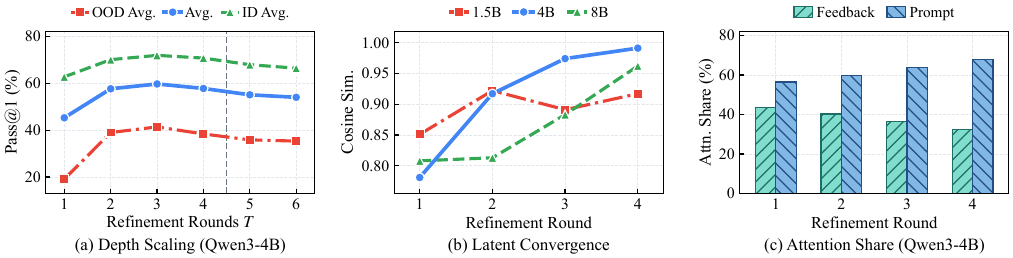}
  \vskip -0.06in
  \caption{Depth scaling and latent dynamics. (a)~Pass@1 across depths $T = 1$--$6$ ($T = 5, 6$ beyond the dashed line are extrapolated). (b)~Consecutive latent cosine similarity across backbones. (c)~Cross-attention share between $M_Q$ and $F_t$.}
  \label{fig:scaling_dynamics}
  \vskip -0.10in
\end{figure*}

\paragraph{Latency and Tokens.}
Table~\ref{tab:efficiency} compares inference cost on Qwen3-4B (profiling details in Appendix~\ref{app:setup}). Although LoopIn runs three pre-decoding rounds, it is 27.8\% faster than open-loop LRT (23.5\,s vs.\ 32.5\,s) while reaching higher Pass@1 (59.7\% vs.\ 57.7\%). Autoregressive decoding takes almost all runtime, so shorter answers easily offset the extra latent rounds. Specifically, LoopIn writes 28.4\% fewer tokens than LRT (662 vs.\ 924) and hits the 1,024-token cap on only 25.0\% of questions versus 57.8\% for LRT. Compared with Base and LoopIn-1U, LoopIn adds 1.7\,s and 0.2\,s per question for +2.8 and +1.6 Pass@1.

\begin{table}[t]
\centering
\caption{Inference efficiency on Qwen3-4B over 64 MATH-500 questions (Pass@1: 5-benchmark average).}
\label{tab:efficiency}
\vskip 0.04in
\small
\renewcommand{\arraystretch}{1.0}
\setlength{\tabcolsep}{2.5pt}
\setlength{\aboverulesep}{0pt}
\setlength{\belowrulesep}{0pt}
\begin{tabular}{lccccc}
\Xhline{1.0pt}
Method & Pass@1 & Lat.\,(s) & Tok. & Prep\,(ms) & Mem.\,(GiB) \\
\Xhline{0.8pt}
Base                  & 56.9 & \textbf{21.8} & \textbf{628} & --- & \textbf{7.74} \\
LRT                   & 57.7 & 32.5 & 924 & 62.6 & 8.61 \\
LoopIn-1U             & \underline{58.1} & 23.3 & 649 & 121.2 & 8.66 \\
\hline
LoopIn ($T{=}1$)      & 45.3 & \underline{23.0} & \underline{643} & 110.5 & 8.66 \\
LoopIn ($T{=}2$)      & 57.6 & \underline{23.0} & 645 & 186.7 & 8.66 \\
\hl\textbf{LoopIn ($T{=}3$)} & \hl\textbf{59.7} & \hl 23.5 & \hl 662 & \hl 262.0 & \hl 8.66 \\
LoopIn ($T{=}4$)      & 57.7 & 23.1 & 656 & 324.9 & 8.66 \\
\Xhline{1.0pt}
\end{tabular}
\vskip -0.10in
\end{table}

\paragraph{Overhead and Memory.}
Pre-decoding preparation takes 262.0\,ms for LoopIn, or just 1.1\% of its total latency. Across depths $T = 1$ to $6$, prompt encoding stays flat at about 35\,ms since $\mathrm{KV}_Q$ is cached once, while feedback and reasoner passes scale linearly with $T$ (breakdown in Appendix~\ref{app:efficiency}). Peak memory is 8.66\,GiB across all depths $T = 1$ to $4$ in Table~\ref{tab:efficiency}, matching LoopIn-1U and LRT (8.61\,GiB) and adding 0.92\,GiB over Base for the 0.48B reasoner. Staying flat as $T$ grows confirms that iterative feedback does not expand the prompt KV cache.

\section{Analysis}
\label{sec:analysis}

\subsection{Depth Scaling and Dynamics}
\label{sec:depth_dynamics}

\paragraph{Depth Scaling.}
Figure~\ref{fig:scaling_dynamics}(a) evaluates the same Qwen3-4B checkpoint across inference depths $T = 1$ to $6$ (per-benchmark scores in Appendix~\ref{app:depth_scaling}). Average Pass@1 jumps from 45.3\% at $T = 1$ to 57.6\% at $T = 2$ and peaks at 59.7\% at $T = 3$, matching both the Stage-1 SFT peak (Table~\ref{tab:sft_stage}) and the GRPO depth ($T_{\mathrm{RL}} = 3$). Multi-round refinement helps most outside math: OOD~Avg.\ more than doubles from 19.1\% at $T = 1$ to 41.4\% at $T = 3$, whereas ID~Avg.\ rises from 62.7\% to 71.8\%. Beyond $T = 3$, accuracy declines gradually (57.7\% at $T = 4$) and remains stable when extrapolated past the maximum training depth ($T_{\mathrm{SFT}} = 4$), holding 55.0\% at $T = 5$ and 54.0\% at $T = 6$. Bounded updates (Proposition~\ref{prop:bounded_dynamics}) keep extrapolated states stable instead of diverging. Running past $T_{\mathrm{RL}}$, however, shifts drafts away from the depth tuned by GRPO.

\paragraph{Refinement Dynamics.}
Figures~\ref{fig:scaling_dynamics}(b) and~(c) track how latent states evolve over four rounds. In Figure~\ref{fig:scaling_dynamics}(b), cosine similarity between consecutive latent thoughts rises across all three backbones, reaching 0.99 on 4B and 0.96 on 8B by round~4 (while 1.5B levels off near 0.92). The largest state changes thus happen in the first two rounds, matching why accuracy gains in Figure~\ref{fig:scaling_dynamics}(a) are mostly realized by $T = 3$. In Figure~\ref{fig:scaling_dynamics}(c), cross-attention on Qwen3-4B stays active on both inputs but shifts smoothly over rounds: feedback $F_t$ receives its largest share in round~1 (43.5\%) and decreases to 32.2\% by round~4, while prompt memory $M_Q$ rises from 56.5\% to 67.8\%. Early rounds thus rely more on frozen-LLM feedback to shape the draft, whereas later rounds re-anchor the converging thought to the original question.

\subsection{Causal Role of Feedback}
\label{sec:causal}

\begin{figure*}[t]
  \centering
  \includegraphics[width=\textwidth]{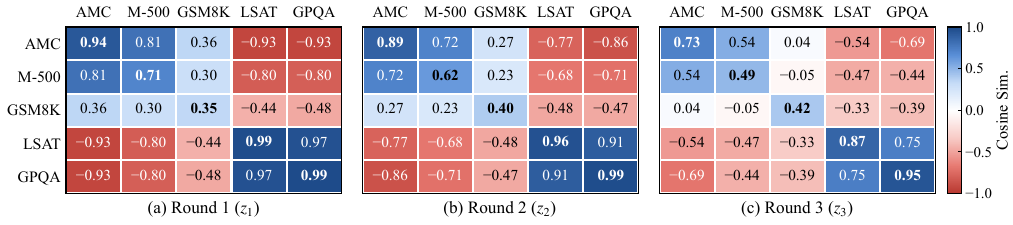}
  \vskip -0.06in
  \caption{Cross-benchmark cosine similarity of centered latent thoughts on Qwen3-4B across rounds $z_1$--$z_3$.}
  \label{fig:geometry}
  \vskip -0.04in
\end{figure*}

\begin{table}[t]
\centering
\caption{Stage-1 SFT Pass@1 (\%) on Qwen3-4B across depths. Subscripts show Avg.\ changes over LRT.}
\label{tab:sft_stage}
\vskip 0.04in
\small
\renewcommand{\arraystretch}{1.0}
\setlength{\tabcolsep}{1.45pt}
\setlength{\aboverulesep}{0pt}
\setlength{\belowrulesep}{0pt}
\begin{tabular}{@{}lcccccl@{}}
\Xhline{1.0pt}
\multirow{2}{*}{Method} & \multicolumn{3}{c}{In-Domain (Math)} & \multicolumn{2}{c}{Out-of-Domain} & \multicolumn{1}{c}{\multirow{2}{*}{Avg.}} \\
\cmidrule(lr){2-4} \cmidrule(lr){5-6}
 & AMC & M-500 & GSM8K & LSAT & GPQA & \\
\Xhline{0.8pt}
LRT                   & 31.3 & \underline{57.8} & \underline{69.7} & 26.1 & \textbf{37.9} & \underline{44.6} \\
LoopIn-1U             & 34.9 & 53.2 & 69.6 & \underline{30.0} & \underline{35.4} & \underline{44.6}\eq{0.0} \\
\hline
LoopIn ($T{=}1$)      & 12.1 & 26.4 & 63.9 & 23.9 & 32.8 & 31.8\dn{12.8} \\
LoopIn ($T{=}2$)      & 13.3 & 25.0 & 55.0 & 17.8 & 29.8 & 28.2\dn{16.4} \\
\hl\textbf{LoopIn ($T{=}3$)} & \hl\textbf{47.0} & \hl\textbf{68.6} & \hl\textbf{78.5} & \hl\textbf{31.7} & \hl 33.3 & \hl\textbf{51.8}\up{7.2} \\
LoopIn ($T{=}4$)      & \underline{37.4} & 52.8 & 65.1 & 28.7 & 33.3 & 43.5\dn{1.1} \\
\Xhline{1.0pt}
\end{tabular}
\vskip -0.10in
\end{table}

\paragraph{Single vs.\ Multi-Round.}
Table~\ref{tab:sft_stage} tests whether a single feedback round suffices by comparing open-loop LRT, single-round LoopIn-1U, and LoopIn ($T{=}1$--$4$) on Qwen3-4B after Stage-1 SFT, before GRPO. LoopIn-1U ties LRT in average Pass@1 (both 44.6\%), showing little gain from one feedback pass. By contrast, three-round LoopIn peaks at 51.8\% (+7.2), leading on four benchmarks with large gains on AMC (47.0\%) and MATH-500 (68.6\%), while $T{=}1$, $T{=}2$, and $T{=}4$ fall short (31.8\%, 28.2\%, and 43.5\%; output lengths in Appendix~\ref{app:depth}). Only GPQA trails slightly after SFT (33.3\% vs.\ 37.9\% for LRT), a gap that Stage-2 GRPO reverses (Table~\ref{tab:main_results}). Multi-round feedback thus helps well before reinforcement learning and motivates $T_{\mathrm{RL}} = 3$.

\paragraph{Feedback Ablations.}
Table~\ref{tab:causal_ablation} tests whether LoopIn relies on live LLM feedback at inference time without retraining. Dropping feedback (w/o~FB) lowers average Pass@1 on all three backbones, and the loss grows sharply with model size: $-0.7$ on 1.5B, $-3.7$ on 4B (below Base at 56.9\%), and $-7.6$ on 8B. The sharpest drops appear outside math, led by GPQA ($-3.0$, $-8.6$, and $-12.2$). On 8B, in-domain math also falls heavily, as the 0.48B reasoner relies more on the larger backbone. To rule out input shift from removing the stream, Stale~$F_0$ repeats the first-round reading across all rounds. Accuracy still drops across all sizes ($-0.9$, $-1.7$, and $-5.8$). Live per-round feedback therefore matters beyond static LLM features.

\begin{table}[t]
\centering
\caption{Feedback and prompt interventions across three backbones (Pass@1,~\%). Subscripts show Avg.\ changes relative to LoopIn.}
\label{tab:causal_ablation}
\vskip 0.04in
\small
\renewcommand{\arraystretch}{1.0}
\setlength{\tabcolsep}{2.3pt}
\setlength{\aboverulesep}{0pt}
\setlength{\belowrulesep}{0pt}
\begin{tabular}{lcccccl}
\Xhline{1.0pt}
\multirow{2}{*}{Variant} & \multicolumn{3}{c}{In-Domain (Math)} & \multicolumn{2}{c}{Out-of-Domain} & \multicolumn{1}{c}{\multirow{2}{*}{Avg.}} \\
\cmidrule(lr){2-4} \cmidrule(lr){5-6}
 & AMC & M-500 & GSM8K & LSAT & GPQA & \\
\Xhline{0.8pt}
\grpseven{DeepSeek-R1-Distill-Qwen-1.5B} \\
\hl\textbf{LoopIn} & \hl 44.6 & \hl 67.0 & \hl 80.4 & \hl 24.4 & \hl 30.8 & \hl\textbf{49.4} \\
Stale $F_0$        & 43.4 & 66.6 & 80.1 & 24.8 & 27.8 & 48.5\dn{0.9} \\
w/o FB             & 44.6 & 67.8 & 80.6 & 22.6 & 27.8 & 48.7\dn{0.7} \\
\hline
\grpseven{Qwen3-4B} \\
\hl\textbf{LoopIn} & \hl 48.2 & \hl 75.0 & \hl 92.3 & \hl 41.3 & \hl 41.4 & \hl\textbf{59.7} \\
Stale $F_0$        & 49.4 & 73.8 & 91.4 & 40.0 & 35.4 & 58.0\dn{1.7} \\
w/o FB             & 44.6 & 74.6 & 92.8 & 35.2 & 32.8 & 56.0\dn{3.7} \\
Shuffled FB        & 47.0 & 75.8 & 91.3 & 39.1 & 39.9 & 58.6\dn{1.1} \\
w/o Prompt         & 47.0 & 75.0 & 91.8 & 40.9 & 38.4 & 58.6\dn{1.1} \\
\hline
\grpseven{DeepSeek-R1-Distill-Llama-8B} \\
\hl\textbf{LoopIn} & \hl 43.4 & \hl 64.6 & \hl 81.7 & \hl 28.3 & \hl 36.4 & \hl\textbf{50.9} \\
Stale $F_0$        & 37.4 & 56.4 & 72.5 & 26.5 & 32.8 & 45.1\dn{5.8} \\
w/o FB             & 41.0 & 56.0 & 71.8 & 23.5 & 24.2 & 43.3\dn{7.6} \\
\Xhline{1.0pt}
\end{tabular}
\vskip -0.10in
\end{table}

\paragraph{Additional Controls.}
Table~\ref{tab:causal_ablation} also reports two further controls on Qwen3-4B. First, replacing $F_t$ with feedback from another question (Shuffled~FB) lowers average Pass@1 by 1.1 points (58.6\%), with drops on both LSAT ($-2.2$) and GPQA ($-1.5$). The reasoner thus uses question-specific feedback rather than treating the feedback slots as a generic prompt bias. Second, removing prompt memory $M_Q$ while keeping $F_t$ (w/o~Prompt) also drops Pass@1 by 1.1 points (GPQA $-3.0$), showing that $M_Q$ complements feedback by preserving question details.

\subsection{Latent Geometry}
\label{sec:geometry}

To examine how multi-round feedback organizes the latent space, we average each question's latent thought $z_t$ across its $L = 256$ slots on Qwen3-4B, subtract the global mean across all five benchmarks, and compute pairwise cosine similarities across rounds $z_1$ to $z_3$ (Figure~\ref{fig:geometry}). After the first feedback round ($z_1$), the representations form a sharp math versus non-math boundary. Competition math benchmarks align closely (0.81 between AMC and MATH-500), non-math tasks nearly collapse together (0.97 between LSAT and GPQA), and math versus non-math pairs are strongly negative (down to $-0.93$).

Across rounds~2 and~3, this coarse domain split sharpens into finer task structure. GSM8K separates from competition math, with its similarity to AMC and MATH-500 dropping from 0.36 and 0.30 at $z_1$ to 0.04 and $-0.05$ at $z_3$, while its own within-benchmark coherence rises from 0.35 to 0.42. Meanwhile, AMC and MATH-500 stay positively aligned (0.54), and LSAT and GPQA begin to separate (0.97 to 0.75) while remaining opposed to math ($-0.33$ to $-0.69$). Self-similarity also drops on harder tasks (AMC 0.94 to 0.73, MATH-500 0.71 to 0.49, LSAT 0.99 to 0.87), separating individual questions from a shared template. LoopIn uses no intermediate latent supervision and trains only on math data, so this coarse-to-fine progression emerges purely from closed-loop interaction with the frozen LLM.

\section{Conclusion}
\label{sec:conclusion}

We revisit the role of frozen large language models in latent reasoning, shifting modular approaches from open-loop drafting to closed-loop interaction. We propose LoopIn, which pairs a frozen LLM with a lightweight external reasoner via multi-round hidden-state feedback and bounded updates without changing backbone weights or native CoT. Across multiple frozen backbones and reasoning domains, LoopIn delivers stronger in-domain and out-of-domain accuracy with lower latency than open-loop methods and constant KV-cache memory. LoopIn still uses a fixed depth and math-only training per backbone. Adaptive depth, broader domains, and larger backbones are natural next steps.

\clearpage

\section*{Impact Statement}

\paragraph{Ethical impacts.}
We believe this work raises no ethical concerns in its motivation, design, experiments, or data usage. All training and evaluation use public reasoning benchmarks and pretrained open-weight models, with no human subjects or private data. LoopIn is intended to study modular latent reasoning with frozen language models for academic and practical use.

\paragraph{Expected societal implications.}
LoopIn improves reasoning by training a small external module instead of updating the full language model. This lowers the compute needed to adapt frozen models under limited budgets and makes modular reasoning easier to deploy across backbones. Because the base LLM stays frozen, its safety behavior and biases remain tied to the base model. Continuous latent thoughts are also harder to inspect step by step than text traces, so sensitive uses should pair LoopIn with aligned backbones and answer checks.

\section*{AI Disclosure Statement}
The authors used generative AI tools to improve the language clarity, readability, and presentation of portions of the manuscript. These tools were not used to generate research ideas, experimental results, or scientific claims. All suggested edits were reviewed, revised, and verified by the authors, who take full responsibility for the accuracy, originality, and integrity of all content in this paper.

\bibliography{references}
\bibliographystyle{icml2027}

\newpage
\appendix
\onecolumn
\numberwithin{equation}{section}
\makeatletter
\setlength{\@fptop}{0pt}
\makeatother

\section{Proofs and Gradient Derivation}
\label{app:proofs}

Throughout this section, for $x \in \mathbb{R}^m$, let $\|x\|_{\mathrm{RMS}} := m^{-1/2}\|x\|_2$, so unit-weight $\mathrm{RMSNorm}$ ($\epsilon = 0$) is $\mathrm{RMSNorm}(x) = x / \|x\|_{\mathrm{RMS}} = \sqrt{m}\,x / \|x\|_2$ for $x \neq \mathbf{0}$. We assume nonzero inputs ($S_{\mathrm{init}}^{(i)} \neq \mathbf{0}$, $f_{\mathrm{out}}(S_t^{(i)}) \neq \mathbf{0}$) and $d_r \ge 2$.

\subsection{Proof of Proposition~\ref{prop:bounded_dynamics}}

\begin{proof}
Fix any round $t \ge 0$ and slot $i \in \{1, \dots, L\}$.

\paragraph{(i) Input RMS norm.}
Let $v = f_{\mathrm{out}}(S_t^{(i)}) \in \mathbb{R}^d \setminus \{\mathbf{0}\}$. By Eq.~\eqref{eq:render},
\begin{equation*}
  \|z_t^{(i)}\|_{\mathrm{RMS}}
  = \left\|\gamma_z\,\frac{v}{\|v\|_{\mathrm{RMS}}}\right\|_{\mathrm{RMS}}
  = \gamma_z,
\end{equation*}
so $\|z_t^{(i)}\|_2 = \gamma_z\sqrt{d}$ in every round.

\paragraph{(ii) Cosine, angular, and step bounds.}
We first bound the angle $\theta := \angle(s, y)$ for any $s, u \in \mathbb{R}^{d_r}$ with $\|u\|_{\mathrm{RMS}} < \|s\|_{\mathrm{RMS}}$ and $y = s + u$. By Cauchy--Schwarz,
\begin{equation*}
  \langle s, y\rangle
  = \|s\|_2^2 + \langle s, u\rangle
  \ge \|s\|_2\big(\|s\|_2 - \|u\|_2\big) > 0,
\end{equation*}
so $y \neq \mathbf{0}$ and $\theta \in [0, \pi/2)$. Since orthogonal projection onto $\mathrm{span}(y)$ minimizes the squared distance from $s$ to $\mathbb{R}y$,
\begin{equation*}
  \|s\|_2^2\sin^2\theta
  = \left\|s - \frac{\langle s, y\rangle}{\|y\|_2^2}\,y\right\|_2^2
  = \min_{c \in \mathbb{R}}\|s - cy\|_2^2
  \le \|s - y\|_2^2
  = \|u\|_2^2.
\end{equation*}
Dividing by $\|s\|_2^2$ (using $\|u\|_2/\|s\|_2 = \|u\|_{\mathrm{RMS}}/\|s\|_{\mathrm{RMS}}$) gives
\begin{equation}
  \sin\theta \le \frac{\|u\|_{\mathrm{RMS}}}{\|s\|_{\mathrm{RMS}}}.
  \label{eq:app_angle}
\end{equation}
Setting $s = S_t^{(i)}$, $u = u_t^{(i)}$, and $s' = S_{t+1}^{(i)} = y / \|y\|_{\mathrm{RMS}}$, we have $\|s\|_{\mathrm{RMS}} = \|s'\|_{\mathrm{RMS}} = 1$ for all $t \ge 0$, $\|u\|_{\mathrm{RMS}} \le \gamma_s < 1$, and $\angle(s, s') = \theta$ because $s'$ is a positive multiple of $y$. Thus $\sin\angle(s, s') \le \gamma_s$, yielding $\angle(s, s') \le \arcsin\gamma_s$ and $\cos(s, s') \ge \sqrt{1 - \gamma_s^2}$, with equality iff $\|u\|_{\mathrm{RMS}} = \gamma_s$ and $c = 1$ is optimal, i.e., $u \perp (s + u)$. It follows immediately that
\begin{equation*}
  \|s' - s\|_{\mathrm{RMS}}
  = \sqrt{2\big(1 - \cos(s, s')\big)}
  \le \sqrt{2\big(1 - \sqrt{1 - \gamma_s^2}\big)},
\end{equation*}
which gives an $L_2$ step bound of $\sqrt{d_r}\,\sqrt{2(1 - \sqrt{1 - \gamma_s^2})} \approx 16.56$ at $\gamma_s = 0.5$ and $d_r = 1024$.

\paragraph{(iii) Normalization Jacobian.}
By the reverse triangle inequality, $\|y_t^{(i)}\|_{\mathrm{RMS}} \ge \|S_t^{(i)}\|_{\mathrm{RMS}} - \|u_t^{(i)}\|_{\mathrm{RMS}} \ge 1 - \gamma_s > 0$. Differentiating $g(y) = \sqrt{d_r}\,y / \|y\|_2$ yields
\begin{equation*}
  J_g(y)
  = \frac{1}{\|y\|_{\mathrm{RMS}}}\left(I_{d_r} - \frac{y y^\top}{\|y\|_2^2}\right)
  = \frac{1}{\|y\|_{\mathrm{RMS}}}\,\Pi_{y^\perp}.
\end{equation*}
Here $\Pi_{y^\perp}$ is an orthogonal projection of rank $d_r - 1 \ge 1$, so $\|\Pi_{y^\perp}\|_2 = 1$ and
\begin{equation*}
  \left\|\frac{\partial\,\mathrm{RMSNorm}(y_t^{(i)})}{\partial y_t^{(i)}}\right\|_2
  = \|J_g(y_t^{(i)})\|_2
  = \frac{1}{\|y_t^{(i)}\|_{\mathrm{RMS}}}
  \le \frac{1}{1 - \gamma_s}.
\end{equation*}
For $\epsilon > 0$, $g_\epsilon(y) = y / \sqrt{\|y\|_{\mathrm{RMS}}^2 + \epsilon}$ has Jacobian $(\|y\|_{\mathrm{RMS}}^2 + \epsilon)^{-1/2}\big(I_{d_r} - \frac{yy^\top}{\|y\|_2^2 + d_r\epsilon}\big)$, with eigenvalues $1$ on $y^\perp$ and $\frac{d_r\epsilon}{\|y\|_2^2 + d_r\epsilon} \in (0, 1)$ along $y$. At any fixed $y \neq \mathbf{0}$, its spectral norm is $(\|y\|_{\mathrm{RMS}}^2 + \epsilon)^{-1/2} < \|y\|_{\mathrm{RMS}}^{-1}$ (and $\le \epsilon^{-1/2}$ globally); propagating $\epsilon$ through $S_t^{(i)}$ shifts the $(1-\gamma_s)^{-1}$ bound by $O(\epsilon)$ (for $\gamma_s = 0.5, \epsilon = 10^{-6}$, to $2 + 4\times 10^{-6}$).
\end{proof}

\begin{remark}[Learned positive RMSNorm weights]
\label{rem:weighted_rmsnorm}
Suppose the output and state $\mathrm{RMSNorm}$ layers (including $S_0$) use positive diagonal weights $w_z \in \mathbb{R}_{>0}^d$ and $w_s \in \mathbb{R}_{>0}^{d_r}$, with $W_s = \mathrm{diag}(w_s)$, $w_{s,\min} > \gamma_s$, and $\kappa_s := w_{s,\max}/w_{s,\min}$.
\begin{itemize}[leftmargin=1.4em, itemsep=2pt, topsep=2pt]
  \item \textit{Scale.} For $x \in \mathbb{R}^m \setminus \{\mathbf{0}\}$ and $w > 0$, setting $\hat x = x / \|x\|_{\mathrm{RMS}}$ gives $\sum_j \hat x_j^2 / m = 1$, so $\|W\hat x\|_{\mathrm{RMS}}^2 = \sum_j (\hat x_j^2 / m) w_j^2 \in [w_{\min}^2, w_{\max}^2]$. Hence $\gamma_z w_{z,\min} \le \|z_t^{(i)}\|_{\mathrm{RMS}} \le \gamma_z w_{z,\max}$ and $\|S_t^{(i)}\|_{\mathrm{RMS}} \in [w_{s,\min}, w_{s,\max}]$ for all $t \ge 0$.
  \item \textit{Angle.} Substituting $\|s\|_{\mathrm{RMS}} \ge w_{s,\min}$ into Eq.~\eqref{eq:app_angle} gives $\angle(s, y) \le \arcsin(\gamma_s / w_{s,\min})$. To bound $\angle(y, W_s y)$, set $p_j = y_j^2 / \|y\|_2^2$ and $\mu = \sum_j p_j w_{s,j} > 0$. Since $(w_{s,\max} - w_{s,j})(w_{s,j} - w_{s,\min}) \ge 0$, averaging over $p_j$ and completing the square in $1/\mu$ yields the Kantorovich inequality
  \begin{equation*}
    \frac{1}{\cos^2(y, W_s y)}
    = \frac{\sum_j p_j w_{s,j}^2}{\mu^2}
    \le \frac{w_{s,\min} + w_{s,\max}}{\mu} - \frac{w_{s,\min}w_{s,\max}}{\mu^2}
    \le \frac{(w_{s,\min} + w_{s,\max})^2}{4 w_{s,\min} w_{s,\max}}
    = \frac{(1 + \kappa_s)^2}{4\kappa_s}.
  \end{equation*}
  Thus $\cos(y, W_s y) \ge \frac{2\sqrt{\kappa_s}}{1 + \kappa_s}$, equivalently $\angle(y, W_s y) \le \arcsin\!\big(\frac{\kappa_s - 1}{\kappa_s + 1}\big)$. By the spherical triangle inequality,
  \begin{equation}
    \angle(s, s')
    \le \angle(s, y) + \angle(y, W_s y)
    \le \arcsin\!\left(\frac{\gamma_s}{w_{s,\min}}\right) + \arcsin\!\left(\frac{\kappa_s - 1}{\kappa_s + 1}\right).
    \label{eq:app_weighted_angle}
  \end{equation}
  \item \textit{Jacobian.} Since $\|y_t^{(i)}\|_{\mathrm{RMS}} \ge w_{s,\min} - \gamma_s$, the weighted Jacobian satisfies $\|W_s J_g(y_t^{(i)})\|_2 \le w_{s,\max} / (w_{s,\min} - \gamma_s)$.
\end{itemize}
In our trained checkpoints ($\gamma_s = 0.5$), $w_s = \mathbf{1}$ on Qwen3-4B ($\angle \le 30.0^\circ$, Jacobian $\le 2.00$); $w_s \in [0.9883, 1.0156]$ on DeepSeek-R1-Distill-Qwen-1.5B ($\kappa_s = 1.028$, $\angle \le 31.2^\circ$, Jacobian $\le 2.08$); and $w_s \in [0.9805, 1.0156]$ on DeepSeek-R1-Distill-Llama-8B ($\kappa_s = 1.036$, $\angle \le 31.7^\circ$, Jacobian $\le 2.11$).
\end{remark}

\subsection{Unrolled Closed-Loop Gradient Derivation}

\begin{proposition}[Unrolled Closed-Loop Gradient]
\label{prop:unrolled_grad}
Write one round of Eq.~\eqref{eq:closed_loop} as $S_{t+1} = \mathcal{T}_t(S_t; \phi) := \Psi_\phi\big(S_t, R_\theta(\mathcal{P}_\phi(S_t); Q); Q, t\big)$ (suppressing the fixed $(Q, \theta)$), with per-round state Jacobian $\mathbf{J}_t = \mathbf{J}_t^{\mathrm{int}} + \mathbf{J}_t^{\mathrm{fb}}$ from Eq.~\eqref{eq:jac_decomp}. Using numerator layout for Jacobians, for any differentiable loss $\mathcal{L}(\tilde z_T(\phi))$,
\begin{equation}
\begin{aligned}
  \frac{\mathrm{d}\mathcal{L}}{\mathrm{d}\phi} &= \frac{\partial \mathcal{L}}{\partial \tilde z_T}\left(\frac{\partial \mathcal{P}_\phi}{\partial \phi}\Big|_{S_T} + \frac{\partial \mathcal{P}_\phi}{\partial S_T}\frac{\mathrm{d} S_T}{\mathrm{d}\phi}\right), \\
  \frac{\mathrm{d} S_T}{\mathrm{d}\phi} &= \left(\prod_{k=0}^{T-1}\mathbf{J}_k\right)\!\frac{\partial S_0}{\partial \phi} + \sum_{t=0}^{T-1}\!\left(\prod_{k=t+1}^{T-1}\mathbf{J}_k\right)\!\frac{\partial \mathcal{T}_t}{\partial \phi},
\end{aligned}
\label{eq:app_unrolled}
\end{equation}
where $\prod_{k=a}^{b}\mathbf{J}_k := \mathbf{J}_b \mathbf{J}_{b-1}\cdots \mathbf{J}_a$ (identity when $a > b$), and at fixed $S_t$,
\begin{equation}
  \frac{\partial \mathcal{T}_t}{\partial \phi}
  = \frac{\partial \Psi_\phi}{\partial \phi}
  + \frac{\partial \Psi_\phi}{\partial B_t}
    \frac{\partial R_\theta(\tilde z_t; Q)}{\partial \tilde z_t}
    \frac{\partial \mathcal{P}_\phi}{\partial \phi}.
  \label{eq:app_dt_dphi}
\end{equation}
\end{proposition}

\begin{proof}
Identify $S_t$, $\tilde z_t$, $B_t$, and $\phi$ with their flattened vectors. Since $\mathrm{Clip}_{\gamma_s}(v) = v$ identically on $\|v\|_{\mathrm{RMS}} < \gamma_s$ (as $\gamma_s/\epsilon \gg 1$), it is smooth everywhere except on the measure-zero sphere $\|v\|_{\mathrm{RMS}} = \gamma_s$, so all derivatives hold almost everywhere. Moreover, prompt encoding $H_Q$ is detached and $\theta$ is fixed, so $\phi$ affects $\mathcal{L}$ only through $\tilde z_T(\phi) = \mathcal{P}_\phi(S_T(\phi))$, yielding the first identity in Eq.~\eqref{eq:app_unrolled}. For each $k \in \{0, \dots, T-1\}$, applying the chain rule to $S_{k+1}(\phi) = \mathcal{T}_k(S_k(\phi); \phi)$ recovers Eq.~\eqref{eq:jac_decomp} for $\mathbf{J}_k = \partial \mathcal{T}_k / \partial S_k$, gives Eq.~\eqref{eq:app_dt_dphi} for $\partial \mathcal{T}_k / \partial \phi$ (holding $S_k$ fixed), and yields the linear recursion
\begin{equation*}
  \frac{\mathrm{d} S_{k+1}}{\mathrm{d}\phi} = \frac{\partial \mathcal{T}_k}{\partial \phi} + \mathbf{J}_k\frac{\mathrm{d} S_k}{\mathrm{d}\phi}.
\end{equation*}
Unrolling from $k = T-1$ down to $k = 0$ with $\frac{\mathrm{d} S_0}{\mathrm{d}\phi} = \frac{\partial S_0}{\partial \phi}$ gives the expression for $\frac{\mathrm{d} S_T}{\mathrm{d}\phi}$. In open-loop modular methods ($B_t = \varnothing$), both $\mathbf{J}_k^{\mathrm{fb}}$ and the second term of Eq.~\eqref{eq:app_dt_dphi} vanish, removing all gradient flow through $\partial R_\theta / \partial \tilde z_t$.
\end{proof}

\section{Architecture Details}
\label{app:arch}

\paragraph{Backbone reasoner.}
$G_\phi$ is initialized from the 28 Transformer layers and final RMSNorm layer of Qwen3-Embedding-0.6B~\citep{zhang2025qwen3} ($d_r = 1024$). Its token embedding table and output head are discarded, and internal KV caching inside $G_\phi$ is disabled. We replace its causal attention mask with an all-zero mask so all $L = 256$ latent slots attend to each other bidirectionally, while keeping rotary position embeddings at slot indices $0, \dots, L-1$. All $T$ refinement rounds share the same Transformer and adapter weights. At round $t$, the learned round embedding $e_t \in \mathbb{R}^{d_r}$ is broadcast across the $L$ slots and added to $S_t$ before layer $0$.

\paragraph{Cross-attention adapters.}
We insert gated cross-attention adapters before layers $\ell \in \mathcal{I}_{\mathrm{ca}} = \{0, 4, 8, 12, 16, 20, 24\}$. Given slot states $U \in \mathbb{R}^{L \times d_r}$ and concatenated memory $M_t = [M_Q \,\Vert\, F_t] \in \mathbb{R}^{(|Q|+L) \times d_r}$, the adapter normalizes queries and memory separately before linear projection:
\begin{equation}
  Q_\ell = \mathrm{RMSNorm}_{q,\ell}(U)\,W_\ell^Q, \qquad
  K_\ell = \mathrm{RMSNorm}_{kv,\ell}(M_t)\,W_\ell^K, \qquad
  V_\ell = \mathrm{RMSNorm}_{kv,\ell}(M_t)\,W_\ell^V,
  \label{eq:app_ca_proj}
\end{equation}
where $W_\ell^Q, W_\ell^K, W_\ell^V \in \mathbb{R}^{d_r \times d_r}$ are bias-free linear layers. Multi-head attention uses the same head count $H$ as $G_\phi$ ($d_h = d_r / H$) with zero dropout. A boolean key-padding mask excludes padded prompt tokens in $M_Q$ while leaving all $L$ feedback slots in $F_t$ unmasked. Concatenating the $H$ head outputs into $C_\ell \in \mathbb{R}^{L \times d_r}$, Eq.~\eqref{eq:adapter} computes $\mathrm{CrossAttn}_\ell(U, M_t) = C_\ell W_\ell^O$ with bias-free $W_\ell^O \in \mathbb{R}^{d_r \times d_r}$, scaled by $g_\ell = \sigma(a_\ell)$ where each scalar $a_\ell$ is initialized to $\mathrm{logit}(0.1)$.

\paragraph{Frozen LLM interface and parameter count.}
The frozen backbones have hidden dimensions $d \in \{1536, 2560, 4096\}$ for DeepSeek-R1-Distill-Qwen-1.5B, Qwen3-4B, and DeepSeek-R1-Distill-Llama-8B, respectively. Three bias-free linear layers connect $d$ and $d_r$: $f_{\mathrm{p}}, f_{\mathrm{fb}}: \mathbb{R}^d \to \mathbb{R}^{d_r}$ and $f_{\mathrm{out}}: \mathbb{R}^{d_r} \to \mathbb{R}^d$. Combining $G_\phi$ ($440.5\mathrm{M}$ parameters), the seven adapters ($29.4\mathrm{M}$), the interface projections, $S_{\mathrm{init}}$, $\{e_t\}$, and $b_s, b_e$, the total trainable parameter count $|\phi|$ is $474.8\mathrm{M}$ (1.5B), $478.0\mathrm{M}$ (4B), and $482.7\mathrm{M}$ (8B). The frozen LLM stays in evaluation mode during both training and inference. For batched prompt encoding, contiguous 0-based position indices are derived from the attention mask (with padding positions set to $0$) so sequence positions stay aligned when $\tilde z_t$ is appended. In each feedback pass, $P_\theta$ reads $\tilde z_t = [\,b_s,\, z_t,\, b_e\,]$ conditioned on $\mathrm{KV}_Q$ without extending the cache, while keeping input gradients active with respect to $\tilde z_t$. We extract the final-layer hidden states $B_t \in \mathbb{R}^{L \times d}$ at the $L$ latent positions and project them via $f_{\mathrm{fb}}$ to obtain $F_t$.

\paragraph{Normalization, initialization, and precision.}
Outside $G_\phi$ and the adapters, one $\mathrm{RMSNorm}$ layer in $\mathbb{R}^{d_r}$ normalizes $S_{\mathrm{init}}$ and each updated state $S_{t+1}$, and a second $\mathrm{RMSNorm}$ layer in $\mathbb{R}^d$ normalizes $f_{\mathrm{out}}(S_t)$ before scaling by $\gamma_z = 0.03$. All newly added $\mathrm{RMSNorm}$ layers and the step-clipping norm $\|\hat S_{t+1}^{(i)} - S_t^{(i)}\|_{\mathrm{RMS}}$ compute mean squares in FP32 with $\epsilon = 10^{-6}$ ($\gamma_s = 0.5$) before casting back. Parameters $S_{\mathrm{init}}$, $\{e_t\}$, and $b_s, b_e$ are initialized from $\mathcal{N}(0, 0.02^2)$. All trainable modules run in BF16, and $\tilde z_t$ is cast to the frozen LLM's embedding precision before each reading pass.

\section{Training and Inference Setup}
\label{app:setup}

All training and evaluation runs use four NVIDIA A100-80G GPUs in BF16; single-GPU latency and memory profiling in Section~\ref{sec:efficiency} runs at batch size 1 on one NVIDIA A100-SXM4-80GB GPU. Stage-1 SFT is implemented in PyTorch with Accelerate, Stage-2 GRPO uses TRL~\citep{vonwerra2022trl} with DeepSpeed ZeRO-2, and evaluation uses Hugging Face Transformers~\citep{wolf2020transformers}.

\paragraph{Stage-1 SFT.}
We train on OpenR1-Math-220k~\citep{face2025open} for two epochs with loop depth $T_{\mathrm{SFT}} = 4$ and an effective batch size of 128. Each question is formatted with the backbone's chat template (capped at 1,024 tokens), and the target sequence is the reference solution followed by the end-of-sequence token (capped at 2,048 tokens). The cross-entropy loss in Eq.~\eqref{eq:sft} is computed only on target solution tokens. We use AdamW with learning rate $1 \times 10^{-4}$, zero weight decay, a cosine learning-rate schedule with 100 warmup steps, and gradient norm clipping at $1.0$.

\paragraph{Stage-2 GRPO.}
Each step samples 16 questions and generates $K = 8$ rollouts per question (128 rollouts per step) at temperature $1.0$ and loop depth $T_{\mathrm{RL}} = 3$. Prompt and rollout lengths are each capped at 1,024 tokens. Rewards use binary final-answer correctness $r_k \in \{0, 1\}$ with no length penalty. In Eq.~\eqref{eq:grpo}, the Stage-1 SFT checkpoint serves as the fixed KL reference policy $\pi_{\mathrm{SFT}}$ ($\beta = 1 \times 10^{-3}$), with asymmetric clipping bounds $\epsilon_{\mathrm{low}} = 0.2$ and $\epsilon_{\mathrm{high}} = 0.28$, zero warmup, and gradient norm clipping at $1.0$. All three backbones train for 50 steps on the GSM8K~\citep{cobbe2021training} training split at learning rate $3 \times 10^{-5}$; DeepSeek-R1-Distill-Qwen-1.5B then runs 25 additional steps on the MATH~\citep{hendrycks2021measuring} training split at $1 \times 10^{-5}$.

\paragraph{Benchmarks, inference, and compute budget.}
We evaluate on five English benchmarks: GSM8K~\citep{cobbe2021training} (1,319 test problems), MATH-500~\citep{lightman2024let} (500 problems), AMC (83 competition math problems), LSAT-AR from AGIEval~\citep{zhong2024agieval} (230 analytical logic problems), and GPQA Diamond~\citep{rein2024gpqa} (198 graduate-level science problems). During evaluation, all methods decode with temperature $0.6$, top-$p$ $0.95$, and a 1,024-token generation cap. When a response hits the token cap without producing a final answer, we apply s1 budget forcing~\citep{muennighoff2025s1} to elicit a brief final-answer continuation. LoopIn uses $T = 3$ rounds across all three backbones. Published 1.5B Pass@1 baseline scores are cited from \citet{jiang2026rethinking} under matched decoding and budget-forcing settings, while all other results are evaluated in our unified setup. On four A100-80G GPUs, one full SFT and GRPO training run takes approximately 50, 70, and 160 GPU hours for the 1.5B, 4B, and 8B backbones, respectively ($\approx 280$ GPU hours in total for the three final models). All pretrained models, datasets, and code libraries are publicly available and used under their respective academic licenses.

\section{Additional Experimental Results}
\label{app:more_results}

\subsection{Stage-1 SFT Output Lengths}
\label{app:depth}

Table~\ref{tab:app_sft_tokens} complements Table~\ref{tab:sft_stage} by reporting average output lengths for the Qwen3-4B Stage-1 SFT checkpoint (trained at $T_{\mathrm{SFT}} = 4$) evaluated across inference depths $T = 1$ to $4$ without retraining. At $T = 1$ and $T = 2$, responses average 947.7 and 833.7 tokens and often hit the 1,024-token cap, which explains their lower Pass@1 accuracy (31.8\% and 28.2\%). Increasing depth to $T = 3$ cuts average length to 515.3 tokens while achieving the peak SFT accuracy of 51.8\%. At $T = 4$, responses shorten further to 417.2 tokens, yet average accuracy falls to 43.5\%, motivating our choice of $T = 3$ for Stage-2 GRPO and inference.

\begin{table}[ht!]
\centering
\caption{Stage-1 SFT average output tokens on Qwen3-4B across inference depths $T = 1$--$4$ (complementing Table~\ref{tab:sft_stage}). \textbf{Bold} marks the shortest average length per column.}
\label{tab:app_sft_tokens}
\vskip 0.04in
\small
\renewcommand{\arraystretch}{1.0}
\setlength{\tabcolsep}{7pt}
\setlength{\aboverulesep}{0pt}
\setlength{\belowrulesep}{0pt}
\begin{tabular}{lcccccc}
\Xhline{1.0pt}
\multirow{2}{*}{Depth} & \multicolumn{3}{c}{In-Domain (Math)} & \multicolumn{2}{c}{Out-of-Domain} & \multirow{2}{*}{Avg.} \\
\cmidrule(lr){2-4} \cmidrule(lr){5-6}
 & AMC & MATH-500 & GSM8K & LSAT & GPQA & \\
\Xhline{0.8pt}
$T = 1$ & 1050.7 & 1022.6 & 887.7 & 1048.9 & 728.3 & 947.7 \\
$T = 2$ & 982.9 & 905.1 & 691.0 & 1016.1 & 573.2 & 833.7 \\
\hl$T = 3$ & \hl 853.7 & \hl 618.6 & \hl 303.5 & \hl 526.7 & \hl\textbf{274.1} & \hl 515.3 \\
$T = 4$ & \textbf{662.6} & \textbf{477.6} & \textbf{195.6} & \textbf{455.5} & 294.7 & \textbf{417.2} \\
\Xhline{1.0pt}
\end{tabular}
\end{table}

\subsection{Multi-Run Variability}
\label{app:variability}

To assess sensitivity to sampling randomness, Table~\ref{tab:app_multirun} reports the mean and standard deviation of Pass@1 across five independent decoding runs on Qwen3-4B. LoopIn achieves the highest mean accuracy on AMC (48.7\%), MATH-500 (74.8\%), GSM8K (92.0\%), and GPQA (40.6\%), ties Base on LSAT (40.3\%), and outperforms LRT on all five benchmarks. Run-to-run variance is lower than Base and LRT on AMC (2.0 vs.\ 3.2 and 3.0) and LSAT (1.0 vs.\ 3.2 and 1.9), ties LRT on GSM8K (0.3), and is slightly higher on MATH-500 (0.8) and GPQA (2.7).

\begin{table}[ht!]
\centering
\caption{Pass@1 accuracy (\%, mean\,$\pm$\,std over five runs) on Qwen3-4B.}
\label{tab:app_multirun}
\vskip 0.04in
\small
\renewcommand{\arraystretch}{1.0}
\setlength{\tabcolsep}{7pt}
\setlength{\aboverulesep}{0pt}
\setlength{\belowrulesep}{0pt}
\begin{tabular}{lccccc}
\Xhline{1.0pt}
\multirow{2}{*}{Method} & \multicolumn{3}{c}{In-Domain (Math)} & \multicolumn{2}{c}{Out-of-Domain} \\
\cmidrule(lr){2-4} \cmidrule(lr){5-6}
 & AMC & MATH-500 & GSM8K & LSAT & GPQA \\
\Xhline{0.8pt}
Base & 47.0\,$\pm$\,3.2 & 72.9\,$\pm$\,0.6 & 89.9\,$\pm$\,0.5 & \textbf{40.3}\,$\pm$\,3.2 & 37.9\,$\pm$\,0.9 \\
LRT  & 43.9\,$\pm$\,3.0 & 73.8\,$\pm$\,0.4 & 91.9\,$\pm$\,0.3 & 37.1\,$\pm$\,1.9 & 38.7\,$\pm$\,1.5 \\
\hl\textbf{LoopIn} & \hl\textbf{48.7}\,$\pm$\,2.0 & \hl\textbf{74.8}\,$\pm$\,0.8 & \hl\textbf{92.0}\,$\pm$\,0.3 & \hl\textbf{40.3}\,$\pm$\,1.0 & \hl\textbf{40.6}\,$\pm$\,2.7 \\
\Xhline{1.0pt}
\end{tabular}
\end{table}

\clearpage
\subsection{Per-Benchmark Depth Scaling}
\label{app:depth_scaling}

Table~\ref{tab:app_depth_scaling} reports the per-benchmark Pass@1 scores behind Figure~\ref{fig:scaling_dynamics}(a) for the Qwen3-4B Stage-2 GRPO checkpoint evaluated across $T = 1$ to $6$. Increasing depth from $T = 1$ to $T = 3$ improves every benchmark, with the largest gains on non-math tasks (LSAT from 10.4\% to 41.3\%, GPQA from 27.8\% to 41.4\%) alongside strong math gains (AMC from 34.9\% to 48.2\%, MATH-500 from 64.2\% to 75.0\%, peaking at 75.6\% at $T = 2$). Beyond $T = 3$, accuracy declines gradually (57.7\% at $T = 4$) and remains stable under extrapolation to $T = 5$ (55.0\%) and $T = 6$ (54.0\%), with GSM8K at 91.6\% and 90.0\%.

\begin{table}[ht!]
\centering
\caption{Per-benchmark Pass@1 accuracy (\%) on Qwen3-4B (Stage-2 GRPO) across inference depths $T = 1$--$6$, backing Figure~\ref{fig:scaling_dynamics}(a). Depths $T = 5, 6$ are extrapolated beyond $T_{\mathrm{SFT}} = 4$. \textbf{Bold} and \underline{underlined} mark best and second-best results.}
\label{tab:app_depth_scaling}
\vskip 0.04in
\small
\renewcommand{\arraystretch}{1.0}
\setlength{\tabcolsep}{7pt}
\setlength{\aboverulesep}{0pt}
\setlength{\belowrulesep}{0pt}
\begin{tabular}{lcccccc}
\Xhline{1.0pt}
\multirow{2}{*}{Depth} & \multicolumn{3}{c}{In-Domain (Math)} & \multicolumn{2}{c}{Out-of-Domain} & \multirow{2}{*}{Avg.} \\
\cmidrule(lr){2-4} \cmidrule(lr){5-6}
 & AMC & MATH-500 & GSM8K & LSAT & GPQA & \\
\Xhline{0.8pt}
$T = 1$ & 34.9 & 64.2 & 88.9 & 10.4 & 27.8 & 45.3 \\
$T = 2$ & 42.2 & \textbf{75.6} & \textbf{92.3} & \underline{39.6} & 38.4 & 57.6 \\
\hl$T = 3$ & \hl\textbf{48.2} & \hl\underline{75.0} & \hl\textbf{92.3} & \hl\textbf{41.3} & \hl\textbf{41.4} & \hl\textbf{59.7} \\
$T = 4$ & \underline{47.0} & 73.8 & 91.2 & 37.8 & \underline{38.9} & \underline{57.7} \\
\hline
$T = 5$ & 39.8 & 72.2 & \underline{91.6} & 37.8 & 33.8 & 55.0 \\
$T = 6$ & 39.8 & 69.4 & 90.0 & 34.8 & 35.9 & 54.0 \\
\Xhline{1.0pt}
\end{tabular}
\end{table}

\subsection{Preparation Breakdown}
\label{app:efficiency}

\begin{figure}[ht!]
  \centering
  \includegraphics{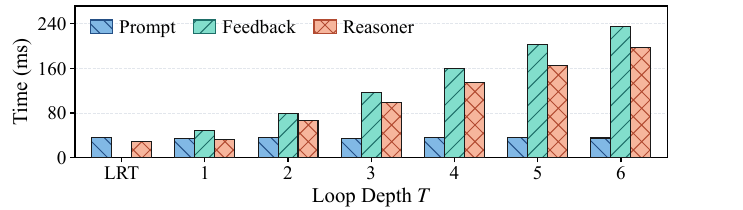}
  \vskip -0.04in
  \caption{Pre-decoding preparation time breakdown per question on Qwen3-4B across LRT and LoopIn ($T = 1$--$6$; 64 MATH-500 questions, single NVIDIA A100-SXM4-80GB). Reasoner combines $G_\phi$, state updates, and projections.}
  \label{fig:app_prep_breakdown}
\end{figure}

Figure~\ref{fig:app_prep_breakdown} and Table~\ref{tab:app_prep_breakdown} decompose pre-decoding preparation latency across five separately timed steps on Qwen3-4B (64 MATH-500 questions, single NVIDIA A100-SXM4-80GB). Across LRT, LoopIn-1U, and LoopIn ($T = 1$--$6$), prompt encoding stays nearly constant at 34.4--36.9\,ms since $\mathrm{KV}_Q$ is cached once. Frozen-LLM feedback passes (48.3 to 234.5\,ms) and reasoner passes (31.9 to 193.1\,ms) scale linearly with $T$, while state updates (0.4--1.8\,ms) and interface projections (0.6--2.2\,ms) remain negligible. Under the 1,024-token cap on these 64 questions, LoopIn ($T = 1$--$4$) triggers truncation on 21.9\%--25.0\% of problems (18.8\% for LoopIn-1U and 23.4\% for Base), compared with 57.8\% for LRT.

\begin{table}[ht!]
\centering
\caption{Pre-decoding preparation breakdown (ms/question) on Qwen3-4B over 64 MATH-500 questions. Separate per-step timing causes sums to differ slightly from end-to-end preparation times in Table~\ref{tab:efficiency}.}
\label{tab:app_prep_breakdown}
\vskip 0.04in
\small
\renewcommand{\arraystretch}{1.0}
\setlength{\tabcolsep}{7pt}
\setlength{\aboverulesep}{0pt}
\setlength{\belowrulesep}{0pt}
\begin{tabular}{lcccccc}
\Xhline{1.0pt}
Method & Prompt & Feedback & Reasoner & Update & Proj. & Sum \\
\Xhline{0.8pt}
LRT                 & 35.4 & 0.0   & 28.8  & 0.0 & 0.4 & 64.6  \\
LoopIn-1U           & 36.9 & 40.6  & 33.6  & 0.5 & 0.6 & 112.1 \\
\hline
LoopIn ($T{=}1$)    & 34.4 & 48.3  & 31.9  & 0.4 & 0.6 & 115.6 \\
LoopIn ($T{=}2$)    & 35.1 & 78.9  & 64.7  & 0.7 & 0.9 & 180.3 \\
\hl\textbf{LoopIn ($T{=}3$)} & \hl 34.8 & \hl 116.6 & \hl 96.4 & \hl 1.0 & \hl 1.2 & \hl 250.1 \\
LoopIn ($T{=}4$)    & 35.7 & 160.1 & 131.5 & 1.3 & 1.6 & 330.2 \\
LoopIn ($T{=}5$)    & 35.3 & 202.2 & 161.3 & 1.5 & 1.9 & 402.1 \\
LoopIn ($T{=}6$)    & 35.0 & 234.5 & 193.1 & 1.8 & 2.2 & 466.6 \\
\Xhline{1.0pt}
\end{tabular}
\end{table}

\end{document}